\documentclass[preprint,12pt]{elsarticle}

\usepackage{amssymb}
\usepackage{amsmath}
\usepackage{booktabs}
\usepackage[table]{xcolor}
\usepackage{adjustbox}
\usepackage{multirow}
\usepackage{array}
\usepackage{placeins}
\usepackage{graphicx}
\usepackage[T1]{fontenc}
\usepackage{microtype}
\usepackage{xurl}
\usepackage[hidelinks,breaklinks,hypertexnames=false]{hyperref}

\usepackage{amssymb}
\usepackage{amsmath}

\makeatletter
\def\ps@pprintTitle{\let\@oddhead\@empty\let\@evenhead\@empty
  \def\@oddfoot{\hfil\thepage\hfil}\let\@evenfoot\@oddfoot}
\makeatother

\begin{document}
\raggedbottom
\begin{frontmatter}
\title{ShadowScape: Joint Shape and Shadow Modeling for Layout-Guided Remote Sensing Image Generation}
\author[nuaa]{Xiao Ling}
\author[nuaa]{Yuxin Zhu}
\author[nuaa]{Qinghong Sheng\texorpdfstring{\corref{cor1}}{}}
\ead{qhsheng@nuaa.edu.cn}
\author[nuaa]{Yihui Wang}
\author[nuaa]{Jun Li}
\author[nuaa]{Bo~Wang}
\author[nuaa]{Xiang Liu}
\cortext[cor1]{Corresponding author.}
\affiliation[nuaa]{organization={College of Astronautics, Nanjing University of Aeronautics and Astronautics},city={Nanjing},postcode={211106},state={Jiangsu},country={China}}
\begin{abstract}
\fontsize{10.95}{12.2}\selectfont Layout-to-image (L2I) generation can reduce the cost of acquiring and annotating remote sensing imagery by synthesizing scenes from specified layouts. Existing methods focus on object location and appearance but give limited attention to the spatial relationship between objects and their cast shadows. Bounding boxes capture little class-specific contour detail. Shadows convey information about shape, relative height, and illumination, so missing or misplaced shadows may impair realism and spatial perception. We propose ShadowScape, a remote sensing image generation framework with control over shape and shadow. A class-conditioned codebook learns discrete shape priors from instance pseudo-masks and uses probability-weighted decoding to predict fine-grained object geometry from rotated box layouts. Our elevation-aware shadow model combines class-level relative elevation priors and pseudo-supervision from local darkness. Through teacher--student distillation, it learns how shadow distributions relate to object geometry and predicts soft shadows and illumination attenuation without manual shadow annotations. Multi-scale spatial conditioning and dual cross-attention jointly guide the synthesis of object structure and local lighting. Across DIOR-R, DOTA, and HRSC, ShadowScape reduces FID by an average of 6.60 relative to the best competing method on each dataset. Ablations show that shape and shadow modeling make complementary contributions to image quality and object recognizability. Shadow interventions show that both shadow presence and position relative to objects affect the responses of object detectors and monocular depth estimators. Augmentation with generated samples also improves downstream detection performance.
\end{abstract}
\end{frontmatter}

\section{Introduction}
Remote sensing imagery is widely used in environmental monitoring~\cite{r1}, land use surveys~\cite{r2}, and disaster response~\cite{r3}. As deep learning has advanced, tasks such as object detection and scene interpretation have come to require large, high-quality annotated datasets. Acquisition opportunities, imaging conditions, and geography make it difficult to obtain images of specific object combinations and spatial arrangements on demand. Dense objects with varying scales and orientations also make manual annotation costly. Conventional augmentation techniques such as rotation, scaling, and flipping~\cite{r4,r5} primarily introduce geometric variation into existing samples. Cropping and copy-and-paste methods~\cite{r6,r7} can rearrange objects but have difficulty adapting their appearance and lighting to the new surroundings. Recent advances in generative modeling offer another way to construct remote sensing scenes on demand. Layout-to-image (L2I) generation uses category labels and bounding boxes to specify object semantics and spatial distributions, enabling object-level spatial control.

Diffusion models have improved both visual quality and conditional control. Generative modeling based on nonequilibrium thermodynamics~\cite{r8}, denoising diffusion probabilistic models (DDPMs)~\cite{r9}, and score-based generative models~\cite{r10} laid the theoretical foundations for diffusion-based generation. Improved DDPM~\cite{r11}, classifier-guided diffusion~\cite{r12}, and latent diffusion models~\cite{r13} improved generation by refining the diffusion process, introducing conditional guidance, and modeling in latent space, respectively. DALL-E 2~\cite{r14}, Imagen~\cite{r15}, and SDXL~\cite{r16} further advanced text-conditioned synthesis. ControlNet~\cite{r17}, T2I-Adapter~\cite{r18}, and GLIGEN~\cite{r19} enabled finer control through spatial conditions such as structural maps, semantic maps, and bounding boxes. These advances have helped remote sensing L2I methods improve object placement, geometric fidelity, and contextual coherence.

\begin{figure}[!htbp]
\centering
\includegraphics[width=\linewidth,height=.73\textheight,keepaspectratio]{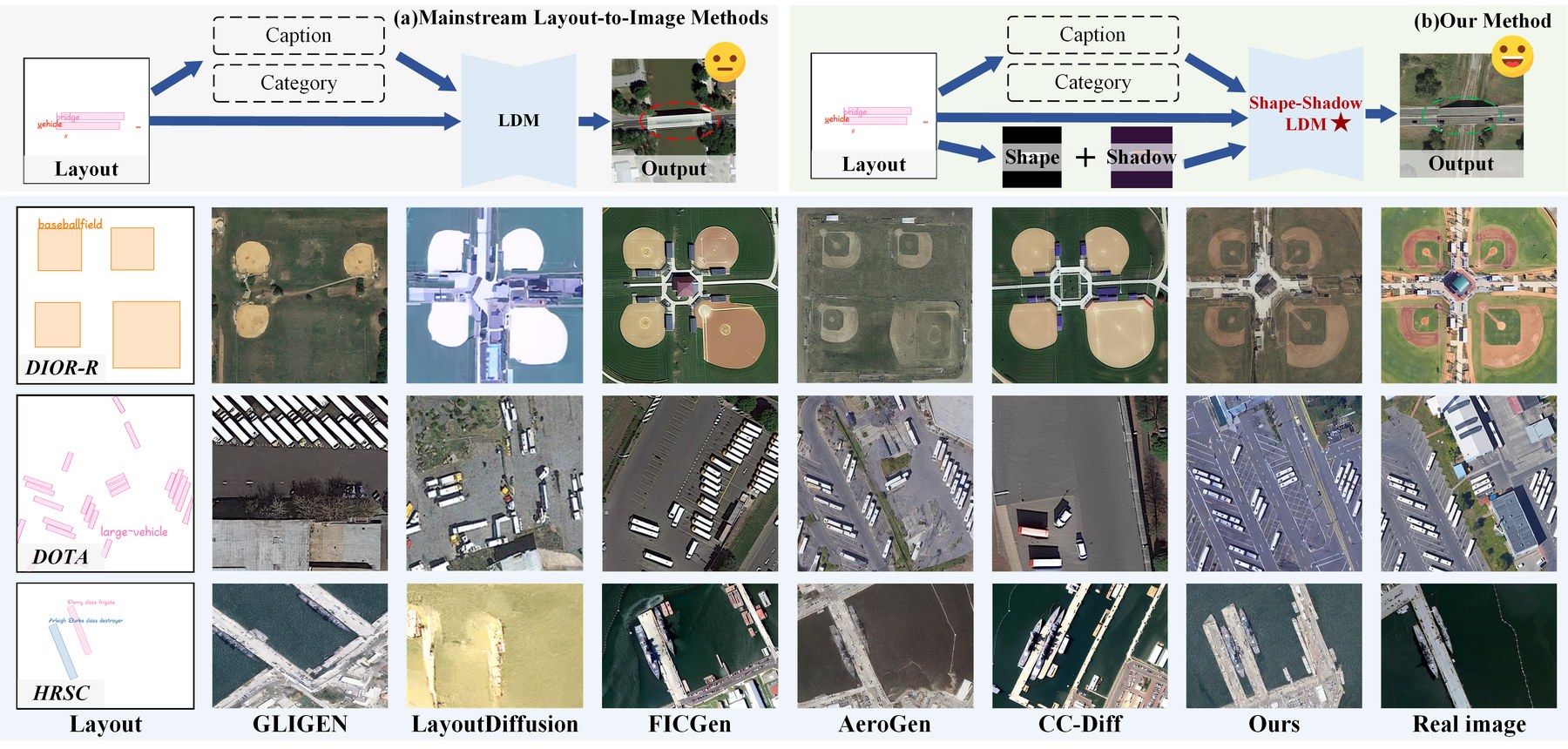}
\caption{Qualitative comparison of representative layout-conditioned remote sensing image generation methods. Given the same layout, the methods differ in object geometry and the distribution of surrounding shadows.}\label{f1}
\end{figure}

Existing remote sensing L2I methods, however, concentrate on object appearance and geometry and give less attention to lighting relationships between objects and their surroundings. Bounding boxes constrain location, scale, and orientation~\cite{r20}, while instance masks also delineate object regions and contours~\cite{r21,r22}. In real remote sensing imagery, elevated objects often cast shadows whose distribution depends on their shape, height, and illumination. These shadows extend beyond object contours, making it difficult to describe the local pattern of light and shade through constraints confined to the object. As Fig.~\ref{f1} shows, representative methods can place objects according to the layout yet sometimes omit shadows, misalign them with objects, or produce unnatural transitions in brightness. Without explicit shadow modeling, the model must infer these lighting relationships implicitly from training images, which limits visual consistency.

Shadows are important cues for perceiving spatial structure~\cite{r23}. The spatial relationship between an object and its cast shadow conveys information about shape, relative height, and scene geometry~\cite{r24,r25}. Changes in shadows can affect recognition by deep neural networks~\cite{r26}, and monocular depth networks use local appearance and spatial cues to infer depth~\cite{r27}. Overhead views limit the visibility of object sides, making cast shadows an additional source of information about vertical structure in remote sensing images~\cite{r28}. For example, the top contours of buildings, storage tanks, and bridges primarily describe their planimetric shapes, whereas nearby shadows help reveal how they relate to the ground. Even when object positions and contours match the layout, implausible shadows may compromise both realism and the spatial information conveyed by the image. A key question is how to preserve object geometry while maintaining plausible spatial relationships between objects and nearby shadows.

Jointly modeling shapes and shadows from a layout presents two challenges. First, rotated boxes provide limited geometric information. Objects of the same class with similar boxes can differ markedly in contour and local structure. Box conditioning alone can lead to distorted outlines, blurred boundaries, and missing details. It also provides an imprecise spatial reference for shadow prediction. Instance masks offer finer constraints but specifying a mask for each object at inference increases the cost of constructing layouts. Second, three-dimensional structure, lighting direction, and imaging geometry jointly determine shadow formation. A two-dimensional layout cannot uniquely determine shadow location, extent, or intensity. Remote sensing detection datasets typically lack instance-specific shadow annotations, object heights, and illumination parameters. Dark surfaces and complex background textures further complicate shadow extraction from real images. These factors make it difficult to learn object shapes and corresponding shadow distributions directly from box layouts.

We propose ShadowScape, a layout-conditioned framework that controls shape and shadow in remote sensing image generation. It constructs spatial conditions for object geometry and local illumination attenuation. To recover fine geometric detail, we learn a discrete shape codebook from instance pseudo-masks in training images, predict codeword probabilities from object classes and rotated boxes, and derive geometric priors by weighted decoding. Our elevation-aware shadow model combines local darkness as pseudo-supervision with class-level relative elevation priors to learn soft shadows and illumination attenuation from real imagery. Knowledge distillation transfers these representations to a layout-driven shadow predictor. The model fuses geometric and shadow conditions spatially to guide diffusion at multiple scales. Given only class labels and rotated boxes, it can thus preserve object geometry and maintain consistent lighting between objects and their surroundings.

Our main contributions are as follows:
\begin{itemize}
\item We introduce ShadowScape, a framework that jointly models shape and shadow for layout-guided remote sensing image generation. It incorporates object geometry and local illumination attenuation into latent diffusion and requires only object classes and rotated boxes at inference.
\item We develop a class-conditioned shape codebook that recovers fine-grained geometric priors from boxes through probability-weighted decoding. Building on these priors, an elevation-aware shadow model combines class-level relative elevation priors and teacher--student distillation to predict shadows around objects without manual shadow annotations.
\item We evaluate generation quality, object fidelity, and controllability on DIOR-R, DOTA, and HRSC. Shadow intervention experiments examine how object detectors and monocular depth estimators respond to shadow changes.
\end{itemize}

\section{Related Work}
\subsection{Controllable Image Generation}
Diffusion models learn the distribution of real images by gradually reversing a noising process, substantially improving image quality and diversity. DDPM~\cite{r9} established a formulation based on noise prediction, and Improved DDPM~\cite{r11} learned the variance of the reverse process to improve sampling efficiency. The latent diffusion model (LDM)~\cite{r13} reduced the computational cost of high-resolution synthesis by moving denoising into a lower-dimensional latent space. DALL-E 2~\cite{r14}, Imagen~\cite{r15}, and SDXL~\cite{r16} further improved text-conditioned image synthesis.

For spatial control, ControlNet~\cite{r17} introduces edge and depth maps through a trainable conditioning branch, T2I-Adapter~\cite{r18} extracts multi-scale structural features with lightweight adapters, and GLIGEN~\cite{r19} associates text semantics with spatial locations to control regional content. These approaches underpin structurally guided diffusion, although constructing dense spatial conditions typically requires additional structural information that is costly to obtain for complex remote sensing scenes.

\subsection{Layout-to-Image Generation}
L2I generation aims to synthesize images whose semantic content matches a given layout. Early work primarily used conditional generative adversarial networks to map spatial structures to images. Pix2Pix~\cite{r29} learns this mapping from paired samples. SPADE~\cite{r30} incorporates semantic regions through spatially adaptive normalization, and LostGAN~\cite{r31} combines scene layouts with instance appearance representations to control multi-object synthesis.

Diffusion models expanded the ways in which layouts are represented and interact with image features. LayoutDiffusion~\cite{r32} establishes spatial correspondences through multi-instance layout encoding and object-aware cross-attention. InstanceDiffusion~\cite{r33} supports conditions at several levels of detail, including points, boxes, and instance masks. Kim et al.~\cite{r21} and Xue et al.~\cite{r22} use regional semantic and spatial constraints to improve local synthesis in complex layouts.

Bounding boxes conveniently specify location and extent but lack contour detail. Instance masks constrain shape more precisely at the cost of additional layout preparation at inference. VQ-VAE~\cite{r34} and VQGAN~\cite{r35} demonstrate that discrete codebooks can compactly represent complex visual structures, suggesting a way to learn reusable shape prototypes from training data. Object geometry alone, however, provides limited control over local lighting because cast shadows extend beyond object contours.

\subsection{Remote Sensing Image Generation}
Remote sensing image synthesis has progressed from scene-level generation to control over semantic regions and individual objects. DiffusionSat~\cite{r36} combines satellite imagery and metadata to support synthesis under different observation conditions. SatSynth~\cite{r37} jointly generates aerial imagery and semantic masks to preserve pixel-level correspondence. CRS-Diff~\cite{r38} introduces multiple spatial conditions, while ControlEarth~\cite{r39} combines regional class prompts and structural conditions to generate 4K remote sensing imagery from semantic layouts.

For object-level control, AeroGen~\cite{r40} supports horizontal and rotated boxes and evaluates generated samples through downstream detection. CC-Diff~\cite{r41} focuses on coherence between objects and their context. FICGen~\cite{r42} improves object representations by decoupling frequency features and context. OF-Diff~\cite{r43} extracts shape priors from layouts and improves object fidelity through a dual-branch diffusion model and consistency constraints.

These methods improve spatial control through localization, context modeling, and shape priors. Their geometric constraints mainly describe object occupancy and contours, with less attention to cast shadows beyond the contours and their spatial relationship to objects. For objects with pronounced vertical structure, missing or displaced shadows can disrupt visual coherence with the surroundings even when contours agree with the layout. Inferring both geometry and local illumination from limited box information remains an open problem.

\subsection{Shadow Modeling and Generation}
Shadows convey information about shape, relative height, and spatial structure~\cite{r23,r24,r25} and can aid height estimation and three-dimensional interpretation in remote sensing~\cite{r28}. Research has approached shadow modeling through illumination decomposition and scene geometry. Luo et al.~\cite{r44} corrected shadows in urban aerial imagery by separating illumination components. Shao et al.~\cite{r45} embedded an illumination model in a generative network for shadow synthesis and removal. EO-NeRF~\cite{r46} renders cast shadows using scene geometry and solar direction. SUNDIAL~\cite{r47} jointly estimates geometry, solar direction, and multiple illumination components and uses shadow ray casting to improve geometric reconstruction and illumination decomposition in satellite imagery.

Diffusion models have spurred interest in shadow synthesis using generative priors. Liu et al.~\cite{r48} combined shadow priors from pretrained diffusion models with intensity modulation to cast shadows for foreground objects in composite images. Zhao et al.~\cite{r49} introduced geometric priors by predicting rotated shadow boxes and matching shadow shapes, injecting spatial constraints into ControlNet to improve geometric plausibility. These studies suggest that object geometry and illumination attenuation can both constrain shadow synthesis.

Existing approaches typically rely on source imagery, foreground objects, or multiple views. In remote sensing L2I generation, only object classes and rotated boxes are available at inference, leaving appearance, three-dimensional structure, and lighting largely unspecified.

In summary, prior work provides spatial control over scene content and improves appearance through structural priors and context modeling. ShadowScape derives two spatial conditions from the same layout. The shape branch predicts codeword probabilities from labels and rotated boxes and decodes weighted code vectors into occupancy, signed distance, and boundary maps. The shadow branch learns through distillation to map layouts to soft shadows and illumination attenuation. Together, these conditions guide diffusion by constraining contours and nearby transitions in brightness.

\section{Methodology}
\begin{figure}[!htbp]
\centering
\includegraphics[width=\linewidth,height=.73\textheight,keepaspectratio]{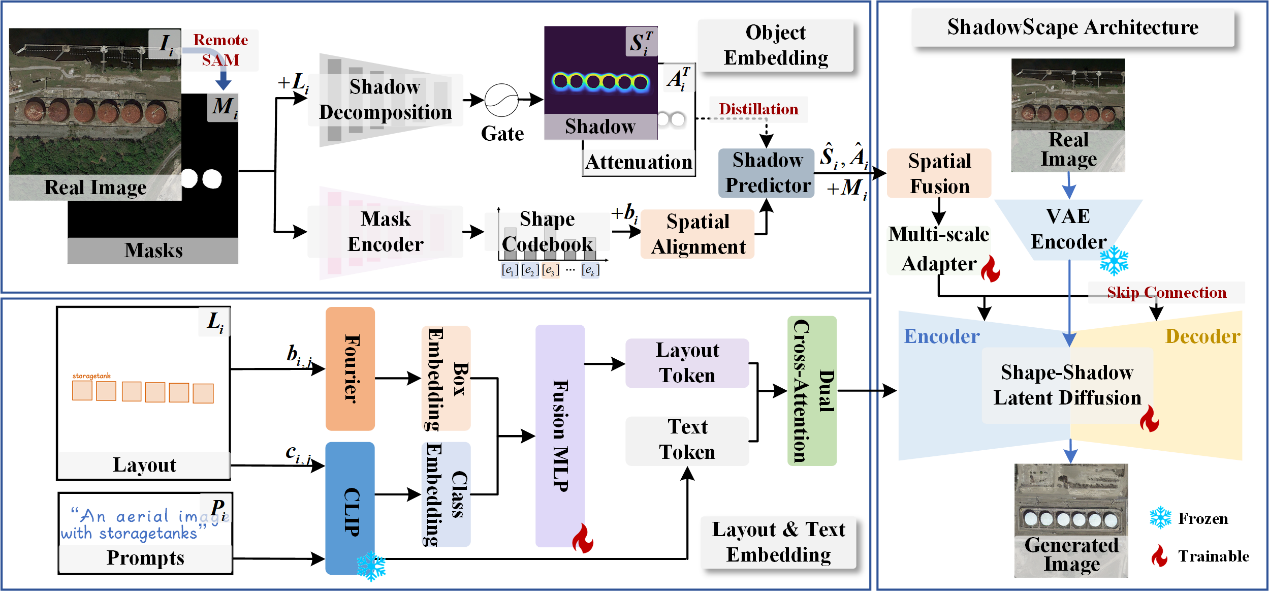}
\caption{Overview of ShadowScape. During training, instance pseudo-masks provide shape priors and the shadow decomposition teacher supervises distillation. At inference, geometric and shadow conditions derived solely from rotated boxes and class labels jointly guide image generation.}\label{f2}
\end{figure}

As shown in Fig.~\ref{f2}, ShadowScape derives object geometry and shadow conditions from rotated bounding boxes and class labels and uses both to guide remote sensing image generation. The framework comprises a shape codebook, elevation-aware shadow modeling, and shape- and shadow-conditioned latent diffusion.

During training, we learn a discrete shape codebook from instance pseudo-masks and train a shadow decomposition teacher on real images and object masks to supervise a layout-driven shadow predictor through distillation. At inference, the model predicts codeword probabilities from the layout and constructs fine-grained geometric conditions by weighted decoding. It then predicts soft shadows and illumination attenuation from layout information and geometric features. After spatial fusion, both conditions enter the diffusion U-Net at multiple scales. The layout sequence and an automatically constructed scene description jointly guide denoising through dual cross-attention.

\subsection{Shape Codebook}
Rotated boxes describe location, scale, and orientation but capture little of the variation in contours across classes and instances. For objects with complex geometry, such as airplanes and ships, the rectangular region can differ substantially from the actual outline. This discrepancy complicates modeling both the object and the shadows around it. We learn a discrete codebook of reusable shape priors from training instances to supplement box layouts with finer geometry.

\begin{figure}[!htbp]
\centering
\includegraphics[width=\linewidth,height=.73\textheight,keepaspectratio]{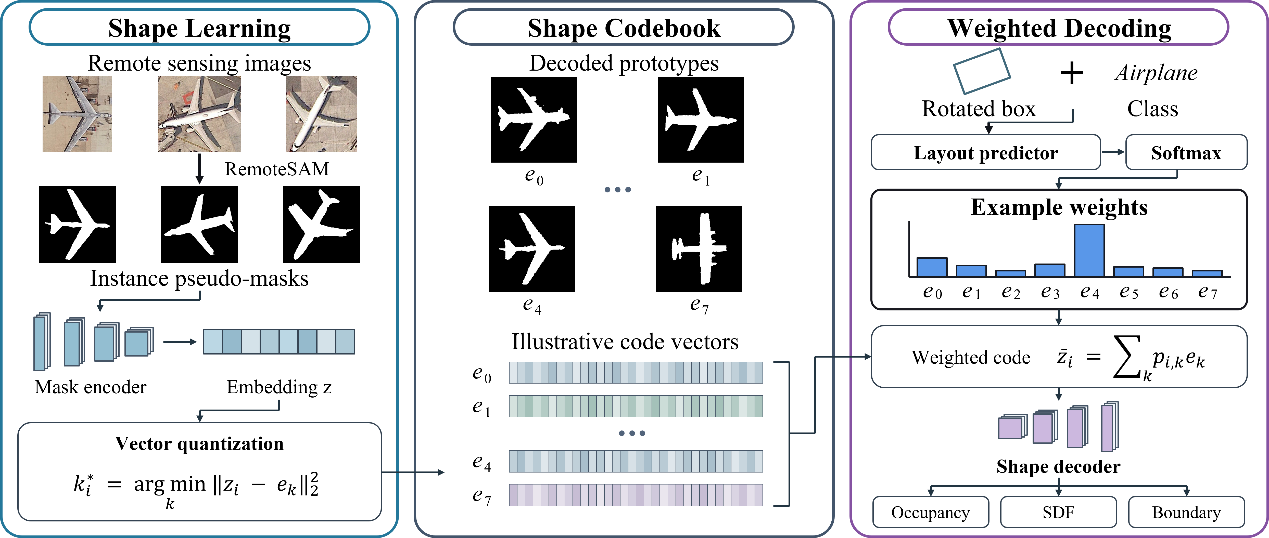}
\caption{Shape codebook learning and weighted decoding. Spatial alignment, feature encoding, and vector quantization yield discrete representations of instance pseudo-masks. The layout predictor estimates codeword probabilities from rotated boxes and class labels for weighted decoding of object geometry.}\label{f3}
\end{figure}

As shown in Fig.~\ref{f3}, we first use RemoteSAM~\cite{r50} to generate instance pseudo-masks for training images. We transform each mask into a common local coordinate system using its rotated box to reduce the effects of position, scale, and orientation on shape learning. A mask encoder extracts an instance shape feature $z_i$. Given a shape codebook with $K$ learnable codewords, we identify the nearest codeword for instance $i$ by Euclidean distance:
\begin{equation}
k_i^*=\arg\min_k\|z_i-e_k\|_2^2,
\end{equation}
where $e_k$ denotes the $k$th code vector. Following vector quantization methods~\cite{r34,r35}, we jointly optimize the encoder, codebook, and decoder using geometric reconstruction, codebook, and commitment losses so that instances with similar contours share discrete shape representations.

Because true contours are unavailable at inference, we use the nearest codeword indices to supervise a layout predictor that estimates codeword probabilities from rotated boxes and class labels. Similar box layouts may correspond to several shapes, and choosing a single codeword can discard useful information from other candidates. We therefore use probability-weighted decoding and aggregate code vectors according to their predicted probabilities:
\begin{equation}
\bar e_i=\sum_{k=1}^{K}p_\varphi(k\mid b_i,c_i)e_k,
\end{equation}
where $p_\varphi(k\mid b_i,c_i)$ is the probability assigned to codeword $k$ for instance $i$ given box $b_i$ and class $c_i$, and $\bar e_i$ is the weighted shape representation.

The shape decoder converts $\bar e_i$ into an occupancy map, a signed distance field (SDF), and a boundary map. These describe the object region, the signed distance from each pixel to the contour, and the contour location, respectively. We map the local geometry of each instance back into image coordinates using its rotated box and aggregate the maps by a soft union to form the image-wide geometric condition $F^M$. We also spatially align the weighted codebook features using the corresponding boxes to obtain $F^C$.

Here, $F^M$ explicitly describes regions and contours, while $F^C$ retains the shape representation before decoding. Both enter the shadow predictor and are later fused with the predicted shadow and illumination attenuation maps.

\subsection{Elevation-Aware Shadow Modeling}
Object geometry, relative height, and scene lighting jointly determine the shape and distribution of cast shadows. A two-dimensional layout provides limited information about vertical structure and its effect on surrounding illumination. Remote sensing detection datasets also typically lack manual shadow annotations and measured object heights. We therefore guide shadow decomposition with class-level relative elevation priors and use teacher--student distillation to transfer shadow representations learned from real images to layout-conditioned synthesis.

\begin{figure}[!htbp]
\centering
\includegraphics[width=\linewidth,height=.73\textheight,keepaspectratio]{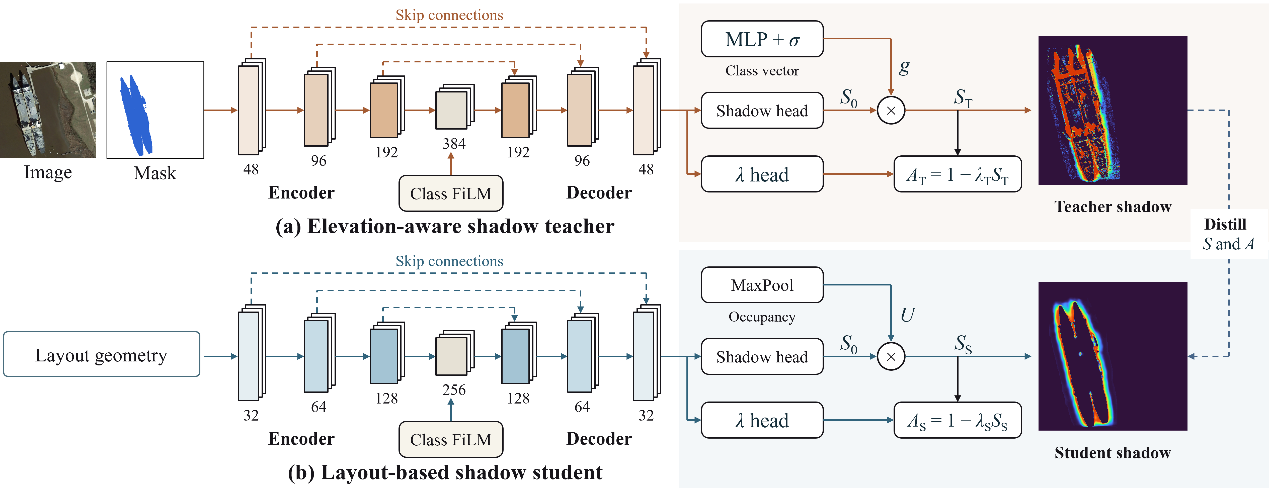}
\caption{Elevation-aware shadow modeling. (a) The shadow decomposition teacher estimates soft shadows and illumination attenuation from real images, object masks, and class-level relative elevation priors. (b) The layout-driven shadow predictor learns the relationship between geometry and shadow distribution through distillation.}\label{f4}
\end{figure}

As shown in Fig.~\ref{f4}, the module consists of a shadow decomposition teacher and a layout-driven shadow predictor. Given a normalized real image and an object mask, the teacher estimates a soft shadow map $S^T$ and an attenuation strength map $\lambda^T$. The former describes the spatial distribution of shadow responses, and the latter controls how strongly shadows affect local brightness. Together they define the illumination attenuation map:
\begin{equation}
A^T=1-\lambda^T\odot S^T,
\end{equation}
where superscript $T$ denotes the teacher and $\odot$ denotes element-wise multiplication. We cap $\lambda^T$ at 0.55 to prevent excessive attenuation. The teacher estimates a relit image by dividing the input image by the attenuation map pixel by pixel and clipping the result to the valid intensity range.

In the absence of manual shadow annotations, local brightness differences provide pseudo-supervision. The teacher measures darkness by the drop in pixel brightness relative to the local mean. It dilates the object mask to define a candidate region covering the object and its surroundings and constructs pseudo-targets for shadows and relighting within that region to reduce interference from unrelated background textures.

To account for differences in vertical structure across classes, we introduce class-level relative elevation priors and regulate the overall shadow response through an image-level gate. For images containing multiple classes, the maximum relative elevation prior among the classes present serves as the supervision target for the gate. The teacher predicts a gating coefficient from scene category information and uses it to modulate the initial soft shadow map from the spatial prediction head. All instances in an image share the coefficient, while the spatial head determines local shadow positions and shapes. Combining elevation priors and local darkness with a sparsity constraint outside the candidate region, an identity constraint in bright regions, and spatial smoothness regularization enables the teacher to learn illumination attenuation in and around objects without manual shadow annotations.

Since the lighting information in real images is unavailable at inference, we train a layout-driven shadow predictor. After training, the teacher remains frozen and supervises the student through distillation. The predictor takes the layout embedding, geometric condition $F^M$, and aligned codebook features $F^C$ as inputs and predicts a soft shadow map $\hat S$ and an illumination attenuation map $\hat A$.

To tie shadow predictions more closely to object locations, we apply max pooling to predicted occupancy to construct a spatial support region covering objects and their surroundings. We apply the same constraint to the student predictions and teacher targets. Outside this region, we set soft shadow and illumination attenuation values to 0 and 1, respectively, to suppress shadow responses in unrelated background areas. The distillation loss is
\begin{equation}
\mathcal L_{\mathrm{distill}}=\|\hat S-\bar S^T\|_1+\|\hat A-\bar A^T\|_1+\beta_{\mathrm{tv}}\operatorname{TV}(\hat S),
\end{equation}
where $\bar S^T$ and $\bar A^T$ are the spatially constrained teacher outputs, $\operatorname{TV}$ denotes total variation, and $\beta_{\mathrm{tv}}$ is its weight. Joint distillation of soft shadows and illumination attenuation teaches the predictor the relationship between object geometry and local brightness patterns. At inference, we retain only the student and use $\hat S$ and $\hat A$ as spatial conditions for diffusion.

\subsection{Shape- and Shadow-Conditioned Latent Diffusion}
ShadowScape guides denoising through spatial and sequential conditioning to exploit geometry, shadow distribution, and scene semantics jointly. The spatial pathway injects shape and shadow features through a multi-scale adapter. The sequence pathway uses dual cross-attention to relate instance layouts and scene descriptions to image features.

\paragraph{Multi-scale spatial conditioning.}
Geometric conditions describe object occupancy and contours, while shadow conditions describe local changes in illumination in and around objects. To capture their spatial relationship, we concatenate image-wide geometry, aligned codebook features, soft shadows, and illumination attenuation along the channel dimension. A spatial fusion network extracts joint conditioning features:
\begin{equation}
F^S=\Phi_S\!\left([F^M,F^C,\hat S,\hat A]\right),
\end{equation}
where brackets denote channel-wise concatenation and $\Phi_S$ denotes the spatial fusion network.

\begin{figure}[!htbp]
\centering
\includegraphics[width=\linewidth,height=.73\textheight,keepaspectratio]{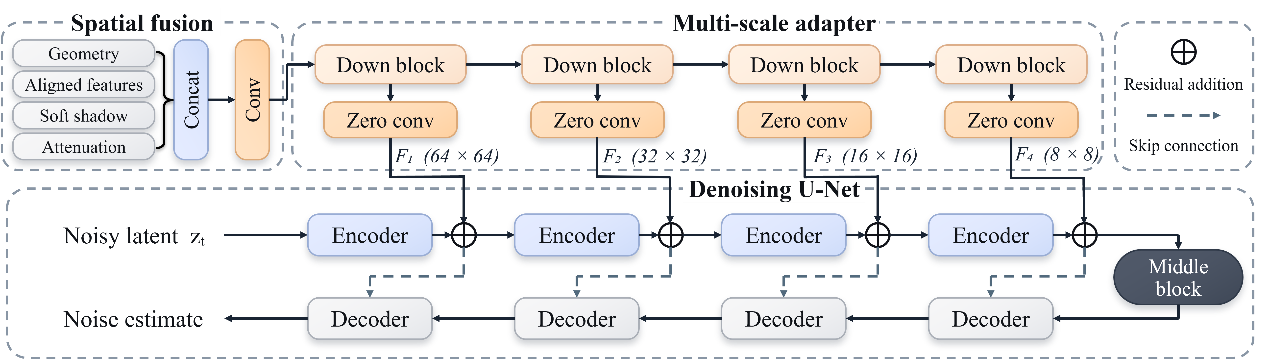}
\caption{Multi-scale spatial conditioning. After spatial fusion, object geometry, aligned codebook features, soft shadows, and illumination attenuation enter the corresponding diffusion U-Net encoder layers through a multi-scale adapter.}\label{f5}
\end{figure}

As shown in Fig.~\ref{f5}, the adapter progressively downsamples $F^S$ to obtain features $F_l^A$ at the resolutions of the diffusion U-Net encoder. Residual addition injects these features into the corresponding layers. Zero-initialized convolutions in the output projections ensure that the adapter initially adds zero residuals to the pretrained network and gradually learns scale-specific representations. Object contours and nearby transitions in brightness can thus jointly constrain generation at different resolutions.

\paragraph{Dual cross-attention.}
To strengthen semantic and spatial consistency with the layout, we construct separate layout and text sequences and use dual cross-attention to let each interact with diffusion features.

For each instance, we apply Fourier positional encoding to the rotated box parameters and concatenate the result with class features from the frozen CLIP text encoder~\cite{r51}. A multilayer perceptron maps the combined features into a common embedding space to form instance tokens, which constitute the layout sequence $T^L$. We also construct a scene description automatically from the layout and encode it with CLIP to obtain the text sequence $T^P$.

\begin{figure}[!htbp]
\centering
\includegraphics[width=\linewidth,height=.73\textheight,keepaspectratio]{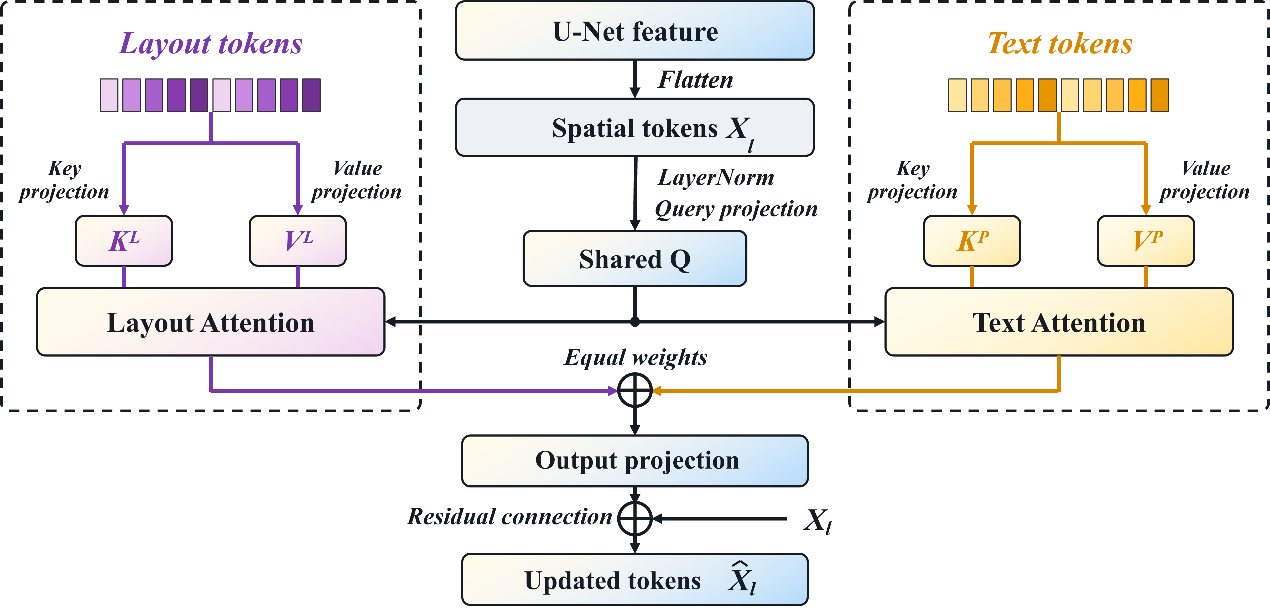}
\caption{Dual cross-attention. The layout and text branches share queries derived from U-Net features and use separate key and value projections.}\label{f6}
\end{figure}

As shown in Fig.~\ref{f6}, we flatten the U-Net features into spatial tokens and apply layer normalization and linear projection to obtain shared queries. Separate linear projections of the layout and text sequences produce the keys and values for each branch. At scale $l$, the attention output of branch $r$ is
\begin{equation}
H_l^r=\operatorname{Softmax}\!\left(\frac{Q_l(K_l^r)^\top}{\sqrt{d_h}}\right)V_l^r,\qquad r\in\{L,P\},
\end{equation}
where $Q_l$ denotes the shared queries, $K_l^r$ and $V_l^r$ denote branch-specific keys and values, $L$ and $P$ denote the layout and text branches, respectively, and $d_h$ is the feature dimension per attention head.

We combine the two outputs with equal weights, apply an output projection, and add the result to the input features through a residual connection. The layout branch links instance classes to rotated boxes, and the text branch supplies scene-level semantics. Together with multi-scale spatial conditioning, these branches guide the model to account for object layout, geometry, and local lighting during generation.

\subsection{Training Objectives}
After learning the shape codebook and distilling the shadow representations, we condition the latent diffusion model on layout-derived geometry and shadows. A frozen variational autoencoder (VAE) encodes a real image $I$ into a latent representation. Adding Gaussian noise $\epsilon$ at a random time step $t$ yields the noisy latent $z_t$. The denoising network predicts the added noise from the layout sequence, text sequence, and multi-scale spatial features. We minimize the mean squared error between the predicted and actual noise:
\begin{equation}
\mathcal L_{\mathrm{diff}}=\mathbb E_{I,\epsilon,t}\!\left[\|\epsilon-\epsilon_\theta(z_t,t,T^P,T^L,\{F_l^A\})\|_2^2\right],
\end{equation}
where $\epsilon_\theta$ denotes the denoising network. During diffusion training, we freeze the VAE, CLIP encoder, and shadow predictor and optimize the spatial fusion module, multi-scale adapter, and conditional attention layers of the U-Net.

To keep conditioning distributions consistent across training and inference, we follow the same procedure in both stages, predicting geometry and shadows and constructing scene descriptions automatically from the input layout. At inference, the model iteratively denoises random Gaussian noise under these conditions. The VAE decoder then converts the resulting latent into a remote sensing image.

\FloatBarrier
\section{Experiments}
\subsection{Experimental Settings}
\subsubsection{Datasets}
We evaluate ShadowScape on DIOR-R~\cite{r1}, DOTA~\cite{r52}, and HRSC~\cite{r53}. Table~\ref{t1} summarizes the datasets. For DIOR-R, we use the original training/validation and test splits. For DOTA, we hold out a subset of independent images from the official training set for testing before dividing the images into nonoverlapping $512\times512$ patches. We transform the rotated box coordinates accordingly and discard patches without annotated objects. For HRSC, we retain the original images and use 26 fine-grained ship categories for conditional generation and evaluation.

All generated images have a resolution of $512\times512$. During training, RemoteSAM~\cite{r50} extracts instance pseudo-masks for auxiliary supervision in shape learning and shadow modeling. Inference requires only class labels and rotated bounding boxes.
\begin{table}[!htbp]
\centering\small
\caption{Statistics of the datasets used in the experiments.}\label{t1}
\setlength{\tabcolsep}{5pt}\renewcommand{\arraystretch}{1.13}
\begin{adjustbox}{max width=\linewidth}
\begin{tabular}{lccc}
\toprule
Dataset & Trainval & Evaluation & Classes \\
\midrule
DIOR-R & 11,725 & 11,738 & 20 \\
DOTA & 23,155 & 8,912 & 15 \\
HRSC & 898 & 157 & 26 \\
\bottomrule
\end{tabular}
\end{adjustbox}
\end{table}

\subsubsection{Implementation Details}
We initialize ShadowScape from pretrained Stable Diffusion~\cite{r13}, use a VAE to encode images into $64\times64$ latent features, and freeze the CLIP~\cite{r51} text encoder. Training comprises three stages.

First, we train the shadow decomposition teacher with AdamW for 100 epochs using a learning rate of $2\times10^{-4}$, weight decay of $10^{-4}$, and batch size of 32. Second, we train the shape codebook, codeword predictor, and shadow predictor. The frozen teacher provides shadow distillation targets. The shadow predictor is a lightweight three-level U-Net trained for up to 30 epochs with the same optimizer settings and a batch size of 4.

Third, we introduce geometry and shadow conditions into the diffusion network and optimize only the spatial fusion module, the multi-scale adapter, and the conditional attention layers of the U-Net. The adapter uses zero initialization. We train with AdamW for 100 epochs at a learning rate of $10^{-5}$ on eight NVIDIA RTX 4090 GPUs with a batch size of one per GPU. Inference uses 200 DDPM~\cite{r9} sampling steps.

\subsubsection{Compared Methods}
We compare ShadowScape with GLIGEN~\cite{r19}, LayoutDiffusion~\cite{r32}, AeroGen~\cite{r40}, CC-Diff~\cite{r41}, and FICGen~\cite{r42}. All methods trained in our experiments use the same data splits, image resolution, layout annotations, and number of training epochs. Methods requiring text share the same scene descriptions constructed automatically from layouts while retaining their original conditioning mechanisms. We also evaluate a variant without the shadow modeling branch (w/o Shadow) to assess the contribution of explicit shadow modeling.

\subsubsection{Evaluation Metrics}
We use FID~\cite{r54}, KID~\cite{r55}, and CMMD~\cite{r56} to measure distributional differences between generated and real images. To assess object fidelity, we use a YOLOv8-OBB~\cite{r57} detector trained on real images and compute YOLOScore AP$_{50}$ and AP$_{50{:}95}$ against the input layouts as reference annotations.

We also examine how object detection and monocular depth estimation respond to shadow interventions using the metrics described in Section 4.5. For downstream detection, we add generated samples to the real training set and evaluate on real test images. We also use R3Det~\cite{r58} to assess the applicability of generated samples across detector architectures.

\subsection{Main Results}
\subsubsection{Qualitative Comparison}
\begin{figure}[!htbp]
\centering
\includegraphics[width=\linewidth,height=.73\textheight,keepaspectratio]{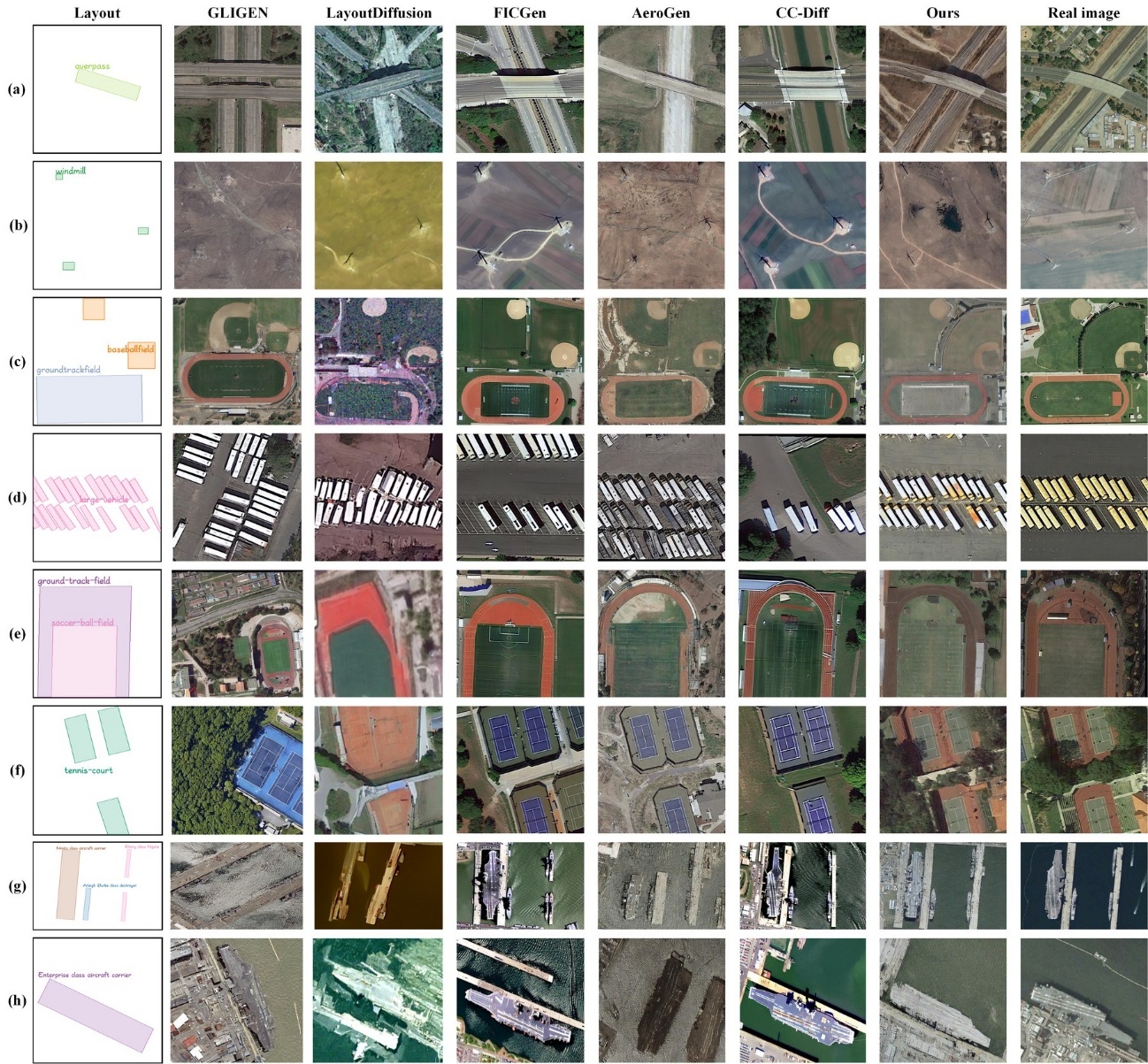}
\caption{Qualitative comparison of layout-to-image generation on DIOR-R (a--c), DOTA (d--f), and HRSC (g--h).}\label{f7}
\end{figure}

Figure~\ref{f7} compares images generated from identical layouts. Some competing methods produce clear background textures but occasionally omit objects, deviate from specified orientations, or arrange instances inconsistently. ShadowScape better preserves contours and spatial relationships between instances while generating background details consistent with the scene.

On DIOR-R, ShadowScape preserves the orientation of oblique objects and the spatial distribution of objects across classes. In dense DOTA scenes, the number, alignment, and relative positions of generated vehicles more closely match the input layout. On HRSC, ShadowScape reproduces elongated ship hulls while preserving differences in scale and relative orientation across instances.

\begin{figure}[!htbp]
\centering
\includegraphics[width=\linewidth,height=.73\textheight,keepaspectratio]{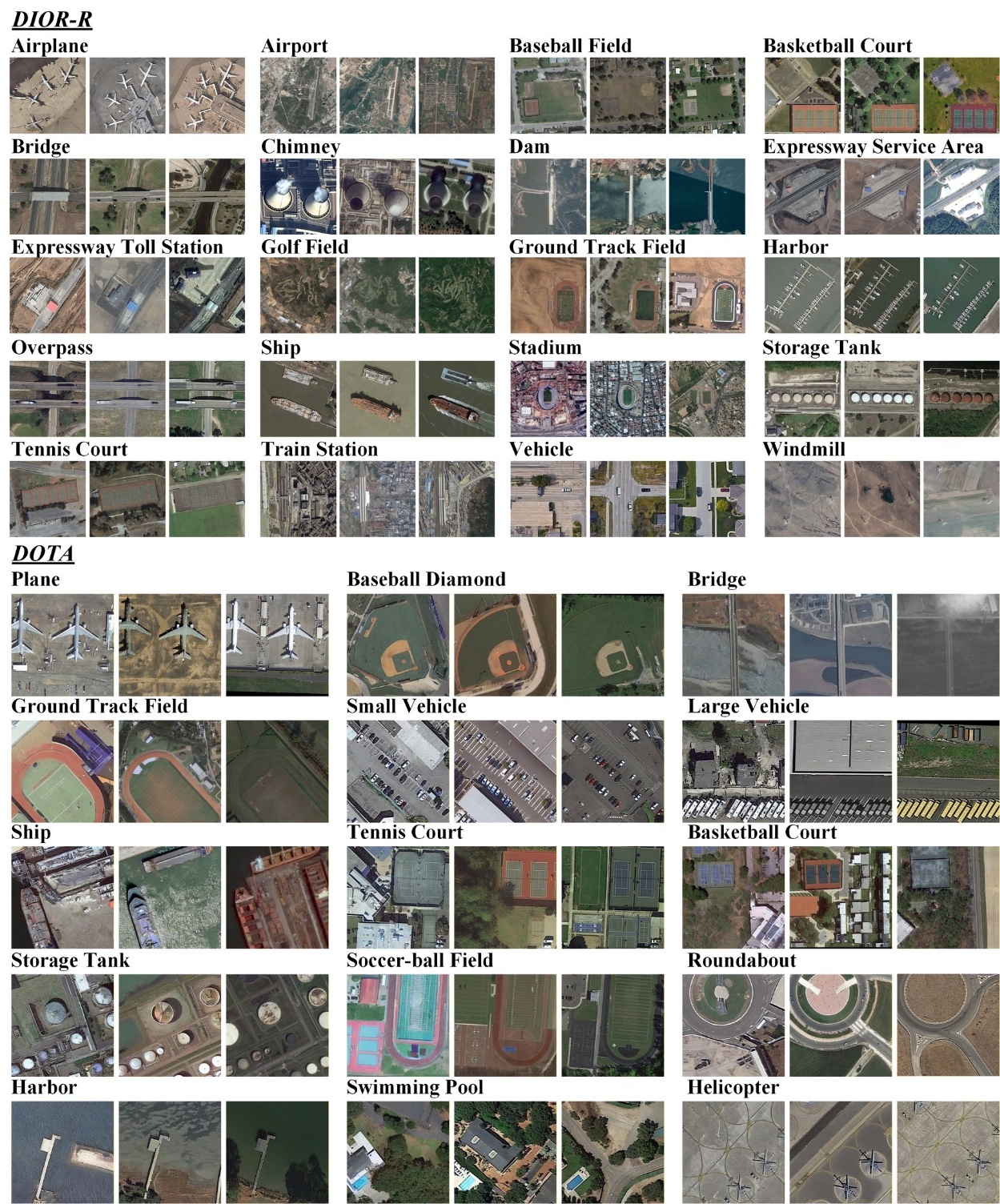}
\caption{Class-wise qualitative comparison on DIOR-R and DOTA. For each category, the three columns correspond to w/o Shadow, ShadowScape, and real images, respectively.}\label{f8}
\end{figure}

Figure~\ref{f8} examines how explicit shadow modeling affects local appearance across DIOR-R and DOTA classes. Both settings preserve the main spatial arrangement, but brightness patterns differ along object edges and in nearby regions. With shadow conditioning, cast shadows around some airplanes, ships, and storage tanks become clearer and more closely related to the object contours. Brightness transitions between objects and the surrounding background also appear more natural.

\subsubsection{Quantitative Comparison}
Table~\ref{t2} summarizes generation quality and object fidelity. ShadowScape achieves the lowest FID and KID on all three datasets. Its FID scores of 23.92, 23.71, and 124.90 on DIOR-R, DOTA, and HRSC improve on the best external baseline for each dataset by 2.16, 8.31, and 9.32, respectively, averaging a reduction of 6.60. ShadowScape achieves the lowest CMMD on DIOR-R and HRSC and ranks second to FICGen on DOTA.

For object fidelity, ShadowScape achieves YOLOScore AP$_{50}$ values of 47.78\%, 64.43\%, and 60.12\%, exceeding the best external baselines by 2.84, 12.83, and 9.59 percentage points, respectively. AP$_{50{:}95}$ reaches 34.51\%, 46.71\%, and 48.36\%, retaining the advantage under stricter localization criteria. These results indicate that the generated objects are recognizable and consistent with the layouts.
\begin{table}[!htbp]
\centering\small
\caption{Quantitative comparison with state-of-the-art methods on DIOR-R, DOTA, and HRSC. The best and second-best results are highlighted in bold and underlined, respectively.}\label{t2}
\setlength{\tabcolsep}{3pt}\renewcommand{\arraystretch}{1.13}
\begin{adjustbox}{max width=\linewidth}
\begin{tabular}{ccccccc}
\toprule
Dataset & Method & FID$\downarrow$ & KID$\downarrow$ & CMMD$\downarrow$ & AP$_{50}$$\uparrow$ & AP$_{50{:}95}$$\uparrow$ \\
\midrule
\multirow{7}{*}[-.35ex]{DIOR-R} & GLIGEN & 28.03 & 0.013 & 25.73 & 2.94 & 0.84 \\
 & LayoutDiffusion & 62.39 & 0.034 & 82.52 & 15.61 & 7.51 \\
 & FICGen & 46.38 & 0.027 & 49.25 & 44.94 & 28.89 \\
 & CC-Diff & 48.19 & 0.030 & 47.68 & 40.05 & 24.10 \\
 & AeroGen & 26.08 & 0.013 & 38.76 & 38.00 & 23.99 \\
\cmidrule(l){2-7}
 & w/o Shadow & \underline{25.01} & \underline{0.012} & \underline{20.45} & \underline{46.66} & \underline{33.34} \\
 & ShadowScape & \textbf{23.92} & \textbf{0.011} & \textbf{19.36} & \textbf{47.78} & \textbf{34.51} \\
\midrule
\multirow{7}{*}[-.35ex]{DOTA} & GLIGEN & 32.02 & \underline{0.012} & 58.69 & 1.88 & 0.42 \\
 & LayoutDiffusion & 56.28 & 0.028 & 88.44 & 6.75 & 2.67 \\
 & FICGen & 32.85 & 0.016 & \textbf{19.24} & 51.60 & 36.97 \\
 & CC-Diff & 51.46 & 0.030 & 33.49 & 40.40 & 25.46 \\
 & AeroGen & 33.09 & 0.019 & 44.33 & 47.69 & 31.44 \\
\cmidrule(l){2-7}
 & w/o Shadow & \underline{24.88} & \underline{0.012} & 25.28 & \underline{63.22} & \underline{45.34} \\
 & ShadowScape & \textbf{23.71} & \textbf{0.011} & \underline{24.12} & \textbf{64.43} & \textbf{46.71} \\
\midrule
\multirow{7}{*}[-.35ex]{HRSC} & GLIGEN & 150.60 & 0.043 & 172.33 & 2.47 & 0.26 \\
 & LayoutDiffusion & 199.54 & 0.068 & 264.42 & 5.98 & 0.75 \\
 & FICGen & 134.22 & 0.034 & 134.90 & 35.98 & 28.56 \\
 & CC-Diff & 137.19 & 0.039 & 134.54 & 50.53 & 38.01 \\
 & AeroGen & 141.39 & 0.039 & \underline{86.31} & 36.94 & 28.05 \\
\cmidrule(l){2-7}
 & w/o Shadow & \underline{128.77} & \underline{0.030} & 86.32 & \underline{58.42} & \underline{47.21} \\
 & ShadowScape & \textbf{124.90} & \textbf{0.029} & \textbf{83.72} & \textbf{60.12} & \textbf{48.36} \\
\bottomrule
\end{tabular}
\end{adjustbox}
\end{table}

Compared with the variant without shadow modeling, introducing shadow conditions reduces FID by 1.09, 1.17, and 3.87 on the three datasets. AP$_{50}$ increases by 1.12, 1.21, and 1.70 percentage points, and AP$_{50{:}95}$ increases by 1.17, 1.37, and 1.15 percentage points, respectively. These results agree with the improvements in local lighting in Fig.~\ref{f8} and suggest that shadow information complements geometric conditions to improve image quality and object recognizability.

Tables~\ref{t3} and~\ref{t4} report class-wise YOLOScore AP$_{50}$ on DIOR-R and DOTA. ShadowScape ranks first in 11 of 20 and 10 of 15 classes, respectively. On DIOR-R, AP$_{50}$ reaches 67.90\% for ships and 42.10\% for storage tanks. On DOTA, it reaches 78.40\% for ships, 80.90\% for helicopters, and 67.10\% for small vehicles. Although some methods outperform ShadowScape on classes such as stadiums and ground track fields, ShadowScape achieves the highest mean average precision on both datasets. Adding shadow modeling improves AP$_{50}$ to varying degrees in every class relative to geometry alone.
\begin{table}[!htbp]
\centering\small
\caption{Class-wise YOLOScore AP$_{50}$ (\%) on DIOR-R.}\label{t3}
\setlength{\tabcolsep}{3pt}\renewcommand{\arraystretch}{1.13}
\begin{adjustbox}{max width=\linewidth}
\begin{tabular}{lccccc}
\toprule
\multirow{2}{*}{Category} & \multicolumn{3}{c}{Competing methods} & \multicolumn{2}{c}{Ours} \\
\cmidrule(lr){2-4}\cmidrule(lr){5-6}
 & FICGen & CC-Diff & AeroGen & w/o Shadow & ShadowScape \\
\midrule
Airplane & 51.40 & 27.70 & 37.20 & 52.47 & \textbf{53.00} \\
Airport & 21.40 & 27.10 & 40.60 & 41.82 & \textbf{42.50} \\
Baseball Field & 65.20 & \textbf{65.80} & 57.40 & 53.59 & 54.70 \\
Basketball Court & \textbf{81.90} & 57.30 & 43.50 & 54.85 & 56.40 \\
Bridge & 7.89 & 4.72 & 18.20 & 21.48 & \textbf{22.20} \\
Chimney & \textbf{74.70} & 73.50 & 66.10 & 53.62 & 54.30 \\
Dam & 30.90 & \textbf{38.20} & 30.80 & 34.94 & 35.80 \\
Expressway Service Area & 45.80 & 25.50 & 53.10 & 51.54 & \textbf{53.20} \\
Expressway Toll Station & 41.80 & 41.80 & 42.90 & 42.97 & \textbf{43.70} \\
Golf Field & \textbf{87.70} & 86.90 & 57.00 & 54.66 & 56.30 \\
Ground Track Field & 43.40 & \textbf{70.50} & 31.40 & 37.68 & 39.20 \\
Harbor & 41.60 & 26.70 & 17.60 & 55.98 & \textbf{56.70} \\
Overpass & 22.40 & 10.80 & \textbf{45.10} & 42.08 & 43.40 \\
Ship & 10.00 & 1.42 & 8.38 & 66.71 & \textbf{67.90} \\
Stadium & 38.90 & \textbf{79.80} & 34.70 & 22.86 & 24.00 \\
Storage Tank & 19.40 & 9.89 & 15.30 & 40.09 & \textbf{42.10} \\
Tennis Court & 70.80 & 38.20 & 55.10 & 71.75 & \textbf{72.40} \\
Train Station & \textbf{80.70} & 78.70 & 53.00 & 36.36 & 36.90 \\
Vehicle & 13.10 & 3.05 & 14.70 & 25.47 & \textbf{27.40} \\
Windmill & 49.90 & 33.40 & 37.90 & 72.28 & \textbf{73.40} \\
\midrule
mAP$_{50}$ & 44.94 & 40.05 & 38.00 & 46.66 & \textbf{47.78} \\
\bottomrule
\end{tabular}
\end{adjustbox}
\end{table}
\begin{table}[!htbp]
\centering\small
\caption{Class-wise YOLOScore AP$_{50}$ (\%) on DOTA.}\label{t4}
\setlength{\tabcolsep}{3pt}\renewcommand{\arraystretch}{1.13}
\begin{adjustbox}{max width=\linewidth}
\begin{tabular}{lccccc}
\toprule
\multirow{2}{*}{Category} & \multicolumn{3}{c}{Competing methods} & \multicolumn{2}{c}{Ours} \\
\cmidrule(lr){2-4}\cmidrule(lr){5-6}
 & FICGen & CC-Diff & AeroGen & w/o Shadow & ShadowScape \\
\midrule
Plane & 69.40 & 61.00 & 74.10 & 76.11 & \textbf{76.70} \\
Baseball Diamond & \textbf{73.10} & 62.60 & 51.90 & 55.22 & 56.00 \\
Bridge & 28.60 & 10.70 & 13.30 & 39.99 & \textbf{40.90} \\
Ground Track Field & 83.90 & \textbf{84.20} & 56.30 & 48.63 & 50.40 \\
Small Vehicle & 14.10 & 6.32 & 31.10 & 65.91 & \textbf{67.10} \\
Large Vehicle & 16.70 & 8.61 & 44.90 & 71.29 & \textbf{72.80} \\
Ship & 6.58 & 3.85 & 23.10 & 77.78 & \textbf{78.40} \\
Tennis Court & 83.20 & 77.70 & 83.20 & 84.09 & \textbf{85.30} \\
Basketball Court & \textbf{76.20} & 66.30 & 51.90 & 39.82 & 41.50 \\
Storage Tank & 24.50 & 16.70 & 43.80 & 67.67 & \textbf{68.90} \\
Soccer-ball Field & \textbf{75.70} & 59.80 & 45.50 & 33.68 & 35.50 \\
Roundabout & \textbf{78.10} & 70.80 & 52.50 & 72.06 & 73.80 \\
Harbor & 45.80 & 31.40 & 55.10 & 63.19 & \textbf{64.20} \\
Swimming Pool & 64.60 & 40.90 & 62.10 & 73.52 & \textbf{74.00} \\
Helicopter & 33.50 & 5.15 & 26.50 & 79.34 & \textbf{80.90} \\
\midrule
mAP$_{50}$ & 51.60 & 40.40 & 47.69 & 63.22 & \textbf{64.43} \\
\bottomrule
\end{tabular}
\end{adjustbox}
\end{table}

\subsection{Ablation Study}
We conduct ablations on DOTA to assess geometric and shadow conditions separately. All experiments retain the class labels and rotated boxes and use identical training and evaluation settings. Table~\ref{t5} reports the results.
\begin{table}[!htbp]
\centering\small
\caption{Ablation studies of geometric conditions and elevation-aware shadow modeling on DOTA.}\label{t5}
\setlength{\tabcolsep}{3pt}\renewcommand{\arraystretch}{1.13}
\begin{adjustbox}{max width=\linewidth}
\begin{tabular}{lccccccccccc}
\toprule
ID & \multicolumn{4}{c}{Geometric Conditions} & \multicolumn{3}{c}{Shadow Modeling} & \multicolumn{2}{c}{Generation Quality} & \multicolumn{2}{c}{Object Fidelity} \\
 & Box & Shape & SDF & Bound. & Shadow & Atten. & Elev. & FID $\downarrow$ & KID $\downarrow$ & AP$_{50}$ $\uparrow$ & AP$_{50{:}95}$ $\uparrow$ \\
\midrule
(a) & $\checkmark$ &  &  &  &  &  &  & 43.61 & 0.026 & 41.72 & 27.86 \\
(b) & $\checkmark$ & $\checkmark$ &  &  &  &  &  & 35.72 & 0.019 & 48.55 & 33.74 \\
(c) & $\checkmark$ & $\checkmark$ & $\checkmark$ &  &  &  &  & 30.15 & 0.015 & 55.16 & 39.11 \\
(d) & $\checkmark$ & $\checkmark$ &  & $\checkmark$ &  &  &  & 31.46 & 0.016 & 53.84 & 38.22 \\
(e) & $\checkmark$ & $\checkmark$ & $\checkmark$ & $\checkmark$ &  &  &  & 24.88 & 0.012 & 63.22 & 45.34 \\
(f) & $\checkmark$ & $\checkmark$ & $\checkmark$ & $\checkmark$ & $\checkmark$ &  &  & 24.34 & 0.012 & 63.68 & 45.72 \\
(g) & $\checkmark$ & $\checkmark$ & $\checkmark$ & $\checkmark$ & $\checkmark$ & $\checkmark$ &  & 23.98 & 0.011 & 64.17 & 46.15 \\
(h) & $\checkmark$ & $\checkmark$ & $\checkmark$ & $\checkmark$ & $\checkmark$ & $\checkmark$ & $\checkmark$ & 23.71 & 0.011 & 64.43 & 46.71 \\
\bottomrule
\end{tabular}
\end{adjustbox}
\end{table}

\subsubsection{Effect of Geometric Conditions}
Configurations (a)--(e) in Table~\ref{t5} compare geometric conditions. Adding shape priors to rotated boxes reduces FID from 43.61 to 35.72 and increases AP$_{50{:}95}$ from 27.86\% to 33.74\%, indicating that the fine contour information supplied by the codebook improves object synthesis.

Adding either the SDF or the boundary map further improves performance. Combining them reduces FID to 24.88 and yields AP$_{50}$ and AP$_{50{:}95}$ of 63.22\% and 45.34\%, outperforming either condition alone. Occupancy, distance, and boundary information thus provide complementary spatial constraints on object geometry.

\subsubsection{Effect of Elevation-Aware Shadow Modeling}
Starting from the full geometric conditions, we examine the contributions of soft shadows, illumination attenuation, and elevation priors. In configurations (f)--(h) of Table~\ref{t5}, adding soft shadows reduces FID from 24.88 to 24.34 and raises AP$_{50{:}95}$ from 45.34\% to 45.72\%. Adding the illumination attenuation map reduces FID to 23.98 and increases AP$_{50{:}95}$ to 46.15\%. Local attenuation information thus improves synthesis beyond the spatial distribution of shadows alone.

The class-level relative elevation prior further reduces FID to 23.71, with AP$_{50}$ and AP$_{50{:}95}$ reaching 64.43\% and 46.71\%. Relative to geometry alone, the full model reduces FID by 1.17 and increases AP$_{50}$ and AP$_{50{:}95}$ by 1.21 and 1.37 percentage points. These results suggest that elevation priors supply additional spatial information for shadow modeling, improving image quality and object fidelity beyond geometric constraints.

\subsection{Analysis of Shape and Shadow Modeling}
\subsubsection{Shape Representation and Fidelity}
\begin{figure}[!htbp]
\centering
\includegraphics[width=\linewidth,height=.73\textheight,keepaspectratio]{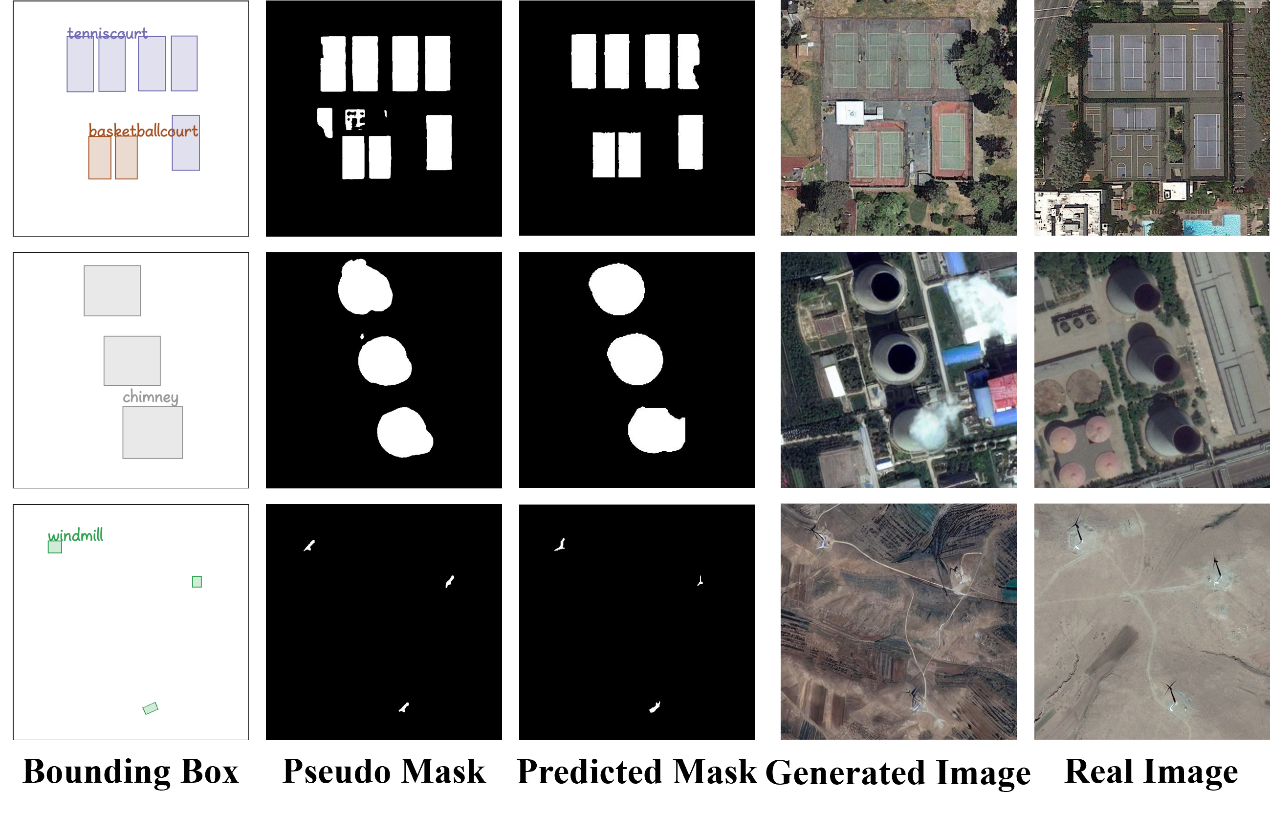}
\caption{Geometric conditions and generated images on DIOR-R. Pseudo-masks are used during training only.}\label{f9}
\end{figure}

Figure~\ref{f9} shows how ShadowScape constructs geometric conditions from rotated boxes. For adjacent sports courts and nearly circular chimneys, the predicted occupancy map distinguishes the spatial extent of individual instances. The SDF describes distances to contours, and the boundary map highlights object edges. Together, these representations provide location and contour information to the generator.

To isolate geometric priors, we fix the generator, disable the shadow branch, and compare shape representations on DOTA. As Table~\ref{t6} shows, the learned codebook reduces FID by 11.47 and 2.17 and improves AP$_{50{:}95}$ by 17.84 and 1.32 percentage points relative to direct mask regression and class-mean templates, respectively.
\begin{table}[!htbp]
\centering\small
\caption{Generation quality and shape fidelity of different geometric priors on DOTA.}\label{t6}
\setlength{\tabcolsep}{3pt}\renewcommand{\arraystretch}{1.13}
\begin{adjustbox}{max width=\linewidth}
\begin{tabular}{lccccccc}
\toprule
Geometric prior & \multicolumn{4}{c}{Generation quality and object fidelity} & \multicolumn{3}{c}{Shape fidelity} \\
 & FID $\downarrow$ & KID $\downarrow$ & AP$_{50}$ $\uparrow$ & AP$_{50{:}95}$ $\uparrow$ & IoU $\uparrow$ & Dice $\uparrow$ & Boundary F1 $\uparrow$ \\
\midrule
Rasterized rotated box & 34.66 & 0.026 & 17.67 & 11.88 & 0.6225 & 0.7232 & 0.7724 \\
Direct mask regression & 36.35 & 0.028 & 31.35 & 27.50 & 0.6345 & 0.7590 & 0.7456 \\
Category mean template & 27.05 & 0.030 & 50.05 & 44.02 & 0.6628 & 0.7857 & 0.7744 \\
Learned codebook & 24.88 & 0.012 & 63.22 & 45.34 & 0.6834 & 0.8057 & 0.8267 \\
RemoteSAM (oracle) & 22.66 & 0.017 & 69.09 & 49.78 & 0.6927 & 0.8100 & 0.8889 \\
\bottomrule
\end{tabular}
\end{adjustbox}
\end{table}

On a subset of 450 DOTA images with 2,112 manually corrected instances, the codebook achieves an IoU of 0.6834, Dice of 0.8057, and boundary F1 of 0.8267. IoU and boundary F1 improve by 2.06 and 5.23 percentage points over class-mean templates, indicating more accurate delineation of instance boundaries. Directly supplying RemoteSAM pseudo-masks serves only as a reference with additional instance information.

To compare decoding strategies, we train the codebook and layout predictor on 4,402 DIOR shape samples, freeze both, and evaluate on 900 shape samples each from the DIOR validation and DOTA transfer sets. Probability-weighted decoding achieves the highest macro-averaged IoU, Dice, and boundary F1 in both settings (Table~\ref{t7}). Compared with selecting the most probable codeword, it improves IoU by 2.88 and 3.41 percentage points, respectively.
\begin{table}[!htbp]
\centering\small
\caption{Shape decoding on DIOR and transfer to DOTA with the codebook and predictor frozen.}\label{t7}
\setlength{\tabcolsep}{5pt}\renewcommand{\arraystretch}{1.13}
\begin{adjustbox}{max width=\linewidth}
\begin{tabular}{lcccc}
\toprule
Evaluation set & Decoding & IoU $\uparrow$ & Dice $\uparrow$ & Boundary F1 $\uparrow$ \\
\midrule
DIOR validation & Sampling & 0.7304 & 0.8152 & 0.5764 \\
 & Argmax & 0.7603 & 0.8391 & 0.6214 \\
 & Weighted & 0.7891 & 0.8635 & 0.6217 \\
\midrule
DOTA transfer & Sampling & 0.6298 & 0.7331 & 0.4023 \\
 & Argmax & 0.6462 & 0.7488 & 0.4166 \\
 & Weighted & 0.6803 & 0.7802 & 0.4189 \\
\bottomrule
\end{tabular}
\end{adjustbox}
\end{table}

We further assess orientation consistency using an oriented object detector trained on real images. Of 41,673 evaluable objects, 72.77\% are successfully matched (Table~\ref{t8}). Among matched objects, the median angular error is $2.43^\circ$, and 94.25\% have errors no greater than $10^\circ$.
\begin{table}[!htbp]
\centering\small
\caption{Orientation consistency with the input layout. Angular statistics use matched objects only.}\label{t8}
\setlength{\tabcolsep}{5pt}\renewcommand{\arraystretch}{1.13}
\begin{adjustbox}{max width=\linewidth}
\begin{tabular}{lccccc}
\toprule
Evaluable objects & Matched (\%) & Mean ($^\circ$) & Median ($^\circ$) & $\leq$ 10$^\circ$ (\%) & $\leq$ 15$^\circ$ (\%) \\
\midrule
41,673 & 72.77 & 3.74 & 2.43 & 94.25 & 98.33 \\
\bottomrule
\end{tabular}
\end{adjustbox}
\end{table}

\subsubsection{Shadow Consistency Analysis}
\begin{figure}[!htbp]
\centering
\includegraphics[width=\linewidth,height=.73\textheight,keepaspectratio]{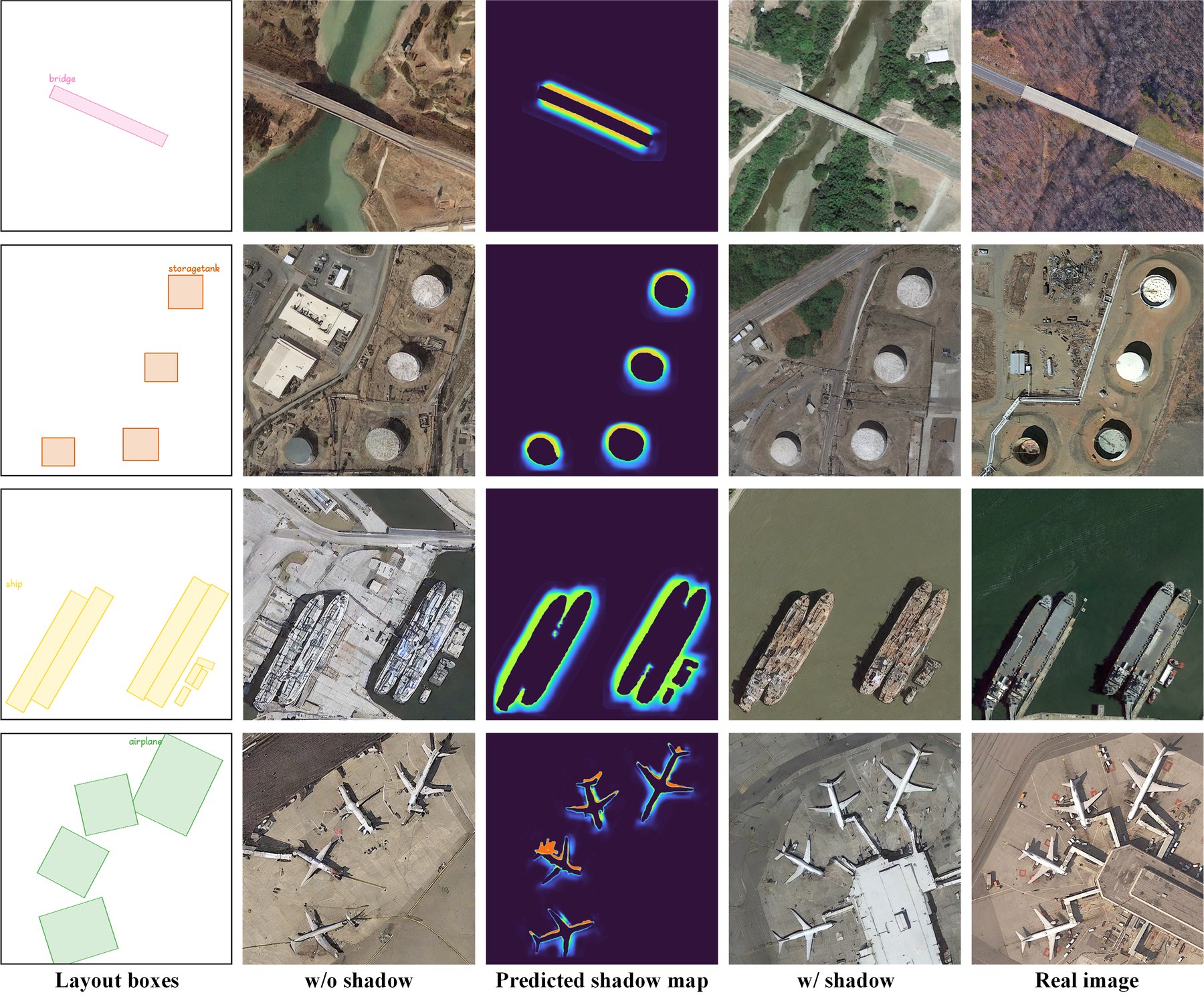}
\caption{Predicted shadow maps and local appearance with and without shadow modeling on DIOR-R.}\label{f10}
\end{figure}

Figure~\ref{f10} compares the spatial distribution of predicted shadows with dark regions in images generated from the same layouts. For storage tanks, responses follow the circular contours, and shadow conditioning makes the dark arc on one side of each tank more prominent. For ships, responses extend along both sides of the longitudinal axis, and the brightness contrast at the hull--water interface becomes clearer. Both sets of results preserve the arrangement and orientation of the main objects.

\subsubsection{Controllable Shape and Shadow Editing}
\begin{figure}[!htbp]
\centering
\includegraphics[width=\linewidth,height=.73\textheight,keepaspectratio]{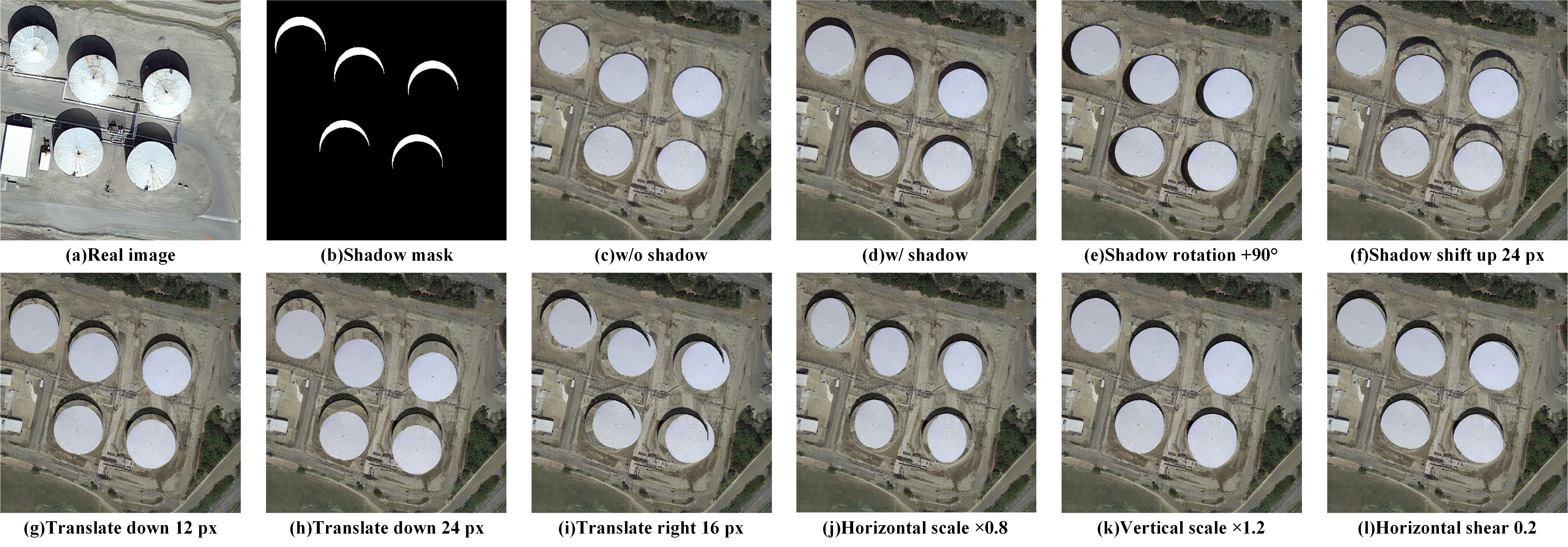}
\caption{Storage tank editing. (a--b) Real image and shadow mask. (c--d) Generation without and with shadows. (e--f) Shadow rotation and translation. (g--l) Object translation, scaling and shearing with the shadow condition fixed.}\label{f11}
\end{figure}

We edit shadows and object geometry separately in a storage tank scene to examine how generation responds to specified conditions. Figures~\ref{f11}(c) and~\ref{f11}(d) show results without and with shadow conditioning under the same layout. With geometry fixed, rotating the shadows by $90^\circ$ or shifting them upward by 24 pixels changes the direction or location of the dark regions around the tanks. The main contours and relative arrangement of the tanks remain largely unchanged.

Figures~\ref{f11}(g)--(l) show geometric edits with the shadow condition fixed. Increasing the downward translation from 12 to 24 pixels increases the displacement of the tanks relative to their original shadows. Horizontal scaling, vertical scaling, and horizontal shearing change tank width, height, and contour inclination, respectively.

\begin{figure}[!htbp]
\centering
\includegraphics[width=\linewidth,height=.73\textheight,keepaspectratio]{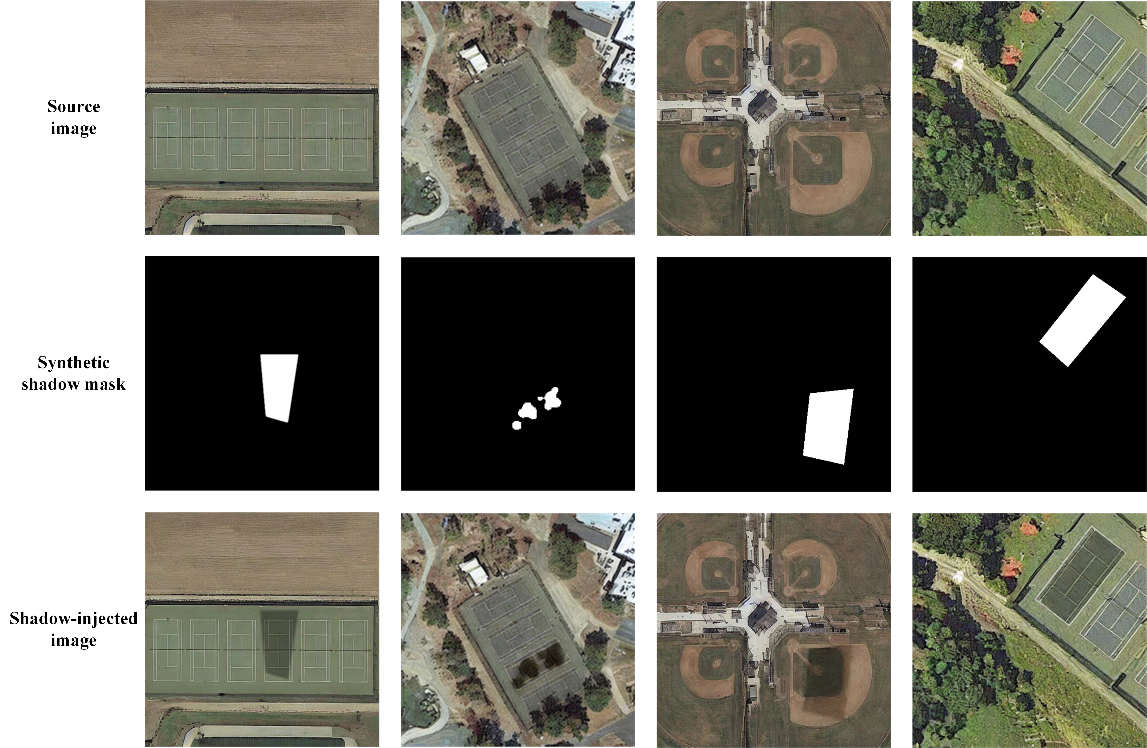}
\caption{Shadow injection on sports fields. Each row shows the source image, synthetic shadow mask and edited image.}\label{f12}
\end{figure}

To examine shadow control over planar regions, we inject synthetic shadows of different shapes onto sports fields. In Fig.~\ref{f12}, both the shapes and coverage of generated shadows vary with the specified masks, while field boundaries and internal markings remain discernible.

\subsection{Analysis of Shadow Interventions}
The preceding experiments examined the effect of shadow modeling on synthesis. We now compare original images with images in which shadows have been removed or shifted to examine how shadow presence and position relative to objects affect detection and monocular depth estimation.

\subsubsection{Object Detection Responses}
We use the YOLOv8-OBB detector~\cite{r57} trained on real imagery to compare mean detection confidence across the three conditions. We use LayerCAM~\cite{r59} to examine the spatial distribution of responses. Within a fixed $160\times160$-pixel neighborhood, we compute the share of responses inside the object box and the local entropy. A higher in-box share indicates greater concentration within the box, while higher entropy indicates greater dispersion across the neighborhood.
\begin{table}[!htbp]
\centering\small
\caption{Detection confidence and spatial distribution of LayerCAM responses under shadow interventions.}\label{t9}
\setlength{\tabcolsep}{5pt}\renewcommand{\arraystretch}{1.13}
\begin{adjustbox}{max width=\linewidth}
\begin{tabular}{lccc}
\toprule
Image condition & Mean confidence & In-box response share & Local entropy \\
\midrule
Original & 0.8191 & 90.89\% & 0.5969 \\
Shadow removed & 0.6425 & 88.69\% & 0.6045 \\
Shadow shifted & 0.6254 & 86.75\% & 0.6125 \\
\bottomrule
\end{tabular}
\end{adjustbox}
\end{table}

As shown in Table~\ref{t9}, removing shadows reduces mean confidence from 0.8191 to 0.6425 and the in-box response share by 2.20 percentage points. Shifting shadows yields a mean confidence of 0.6254, reduces the in-box share by 4.14 percentage points relative to the original images, and increases local entropy from 0.5969 to 0.6125. In the evaluated samples, shifting shadows produces a larger confidence drop and more dispersed responses than removing them.

\begin{figure}[!htbp]
\centering
\includegraphics[width=\linewidth,height=.73\textheight,keepaspectratio]{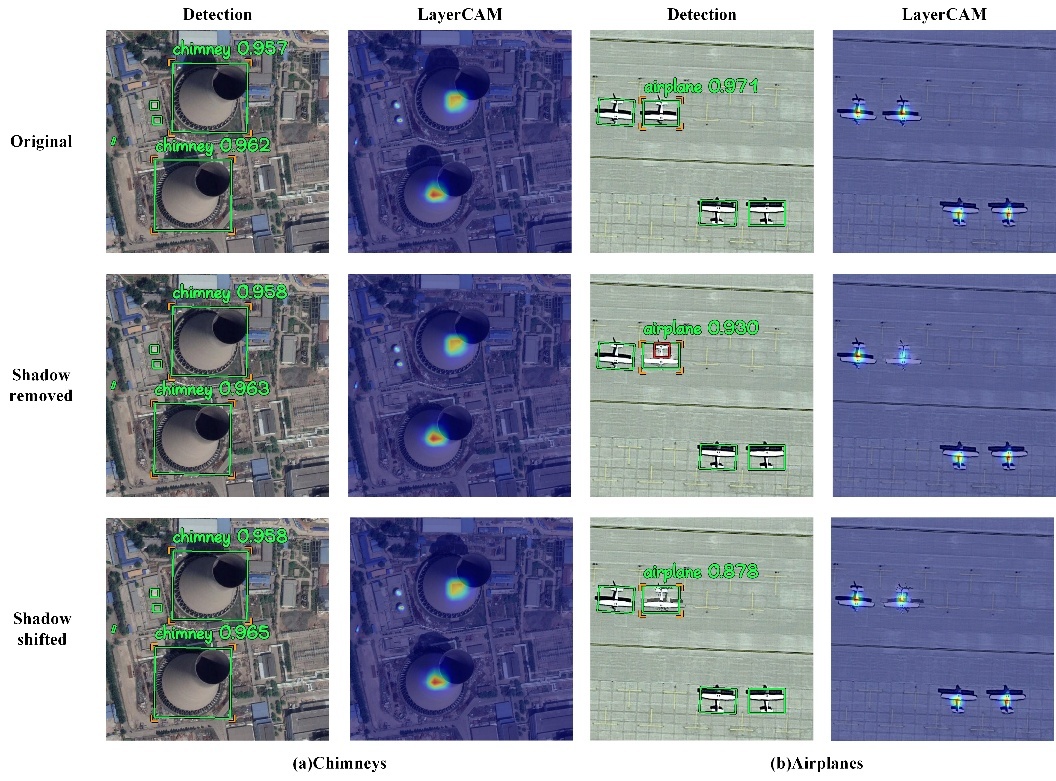}
\caption{Detection and LayerCAM responses for chimneys and airplanes. The bottom row shows shadows shifted 24 pixels to the right.}\label{f13}
\end{figure}

Responses vary across instances (Fig.~\ref{f13}). Both chimneys retain confidence scores above 0.95 under all three conditions. For the airplane with annotated confidence scores, confidence falls from 0.971 to 0.930 after shadow removal and to 0.878 after displacement, accompanied by changes in activation around the fuselage.

\subsubsection{Monocular Depth Responses}
We use Depth Anything~\cite{r60} to estimate monocular depth under all three conditions and examine the effect of shadow changes on local spatial perception. Taking predictions for the original images as the reference, we measure prediction changes within objects and compute Spearman's rank correlation between pixel depth rankings in those regions before and after intervention. We also compare the predicted depth gap between objects and backgrounds.
\begin{table}[!htbp]
\centering\small
\caption{Changes in monocular depth predictions relative to the original image and object--background contrast.}\label{t10}
\setlength{\tabcolsep}{5pt}\renewcommand{\arraystretch}{1.13}
\begin{adjustbox}{max width=\linewidth}
\begin{tabular}{lccc}
\toprule
Intervention & Within-object change & Spearman's $\rho$ & Object--background gap \\
\midrule
Shadow removed & 0.1680 & 0.9442 & 0.2859 \\
Shadow shifted & 0.0744 & 0.9845 & 0.3869 \\
\bottomrule
\end{tabular}
\end{adjustbox}
\end{table}

The within-object change is 0.1680 after removal and 0.0744 after displacement (Table~\ref{t10}). The corresponding Spearman correlations of 0.9442 and 0.9845 indicate that relative depth rankings within objects remain fairly stable despite local changes in predicted values. The object--background depth gap is larger after displacement (0.3869) than after removal (0.2859).

\begin{figure}[!htbp]
\centering
\includegraphics[width=\linewidth,height=.73\textheight,keepaspectratio]{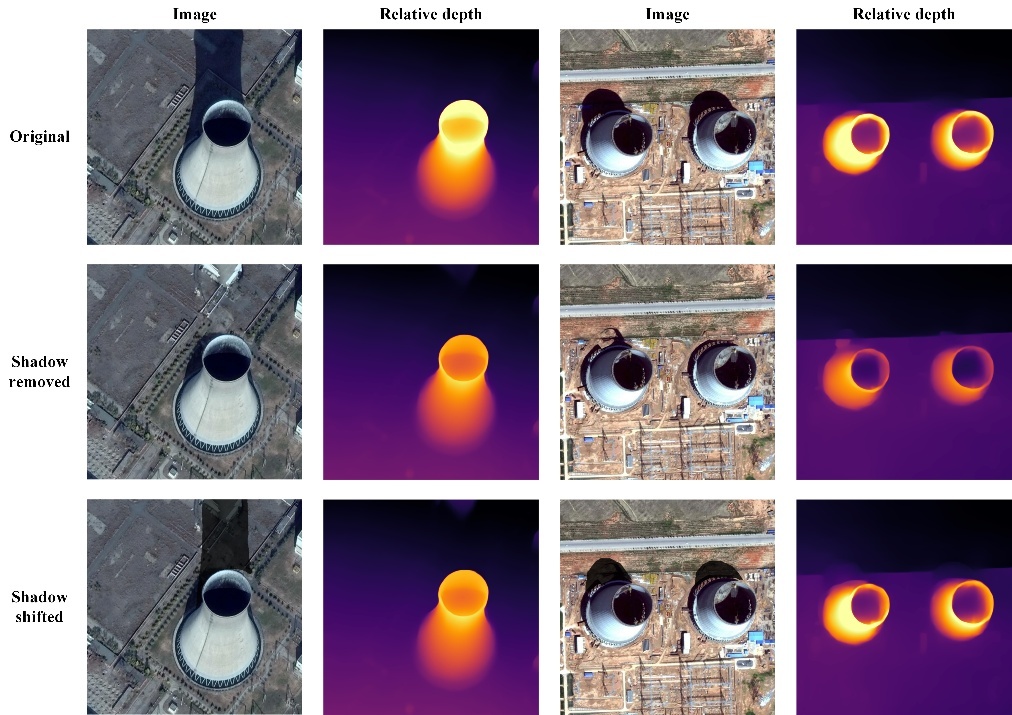}
\caption{RGB images and relative depth predictions for one and two structures. The bottom row shows shadows shifted 24 pixels upward.}\label{f14}
\end{figure}

Figure~\ref{f14} shows where predictions change. Removing or shifting shadows changes depth responses near the tops of objects and in adjacent regions. Responses along object edges and at interfaces with the background also show some sensitivity to these interventions.

\subsection{Downstream Detection Evaluation}
We add samples generated by ShadowScape to the real training set, train YOLOv8-OBB~\cite{r57}, and evaluate on real test images. The augmentation ratio is the number of generated samples divided by the number of real training samples.
\begin{table}[!htbp]
\centering\small
\caption{Detection performance (\%) on real test images at different synthetic-to-real training ratios.}\label{t11}
\setlength{\tabcolsep}{3pt}\renewcommand{\arraystretch}{1.13}
\begin{adjustbox}{max width=\linewidth}
\begin{tabular}{lccccccccc}
\toprule
Ratio & \multicolumn{3}{c}{DIOR-R} & \multicolumn{3}{c}{DOTA} & \multicolumn{3}{c}{HRSC} \\
 & AP$_{50}$ & AP$_{75}$ & mAP$_{50{:}95}$ & AP$_{50}$ & AP$_{75}$ & mAP$_{50{:}95}$ & AP$_{50}$ & AP$_{75}$ & mAP$_{50{:}95}$ \\
\midrule
0\% & 76.22 & 64.99 & 60.22 & 91.77 & 86.83 & 76.84 & 80.88 & 80.20 & 73.30 \\
25\% & 76.30 & 64.70 & 60.41 & 92.33 & 87.64 & 77.59 & 81.80 & 80.33 & 73.40 \\
50\% & 76.30 & 64.31 & 60.02 & 93.10 & 88.75 & 78.62 & 82.59 & 80.97 & 74.00 \\
75\% & 76.54 & 64.55 & 60.27 & 93.47 & 89.11 & 79.23 & 82.97 & 80.32 & 74.62 \\
100\% & 76.72 & 65.17 & 60.72 & 93.46 & 89.25 & 79.39 & 83.20 & 80.71 & 75.09 \\
150\% & 76.97 & 65.44 & 60.93 & 94.16 & 90.45 & 80.62 & 83.23 & 81.22 & 73.97 \\
200\% & 77.36 & 66.18 & 61.59 & 94.59 & 90.96 & 81.41 & 83.49 & 81.13 & 76.52 \\
\bottomrule
\end{tabular}
\end{adjustbox}
\end{table}

\begin{figure}[!htbp]
\centering
\includegraphics[width=\linewidth,height=.73\textheight,keepaspectratio]{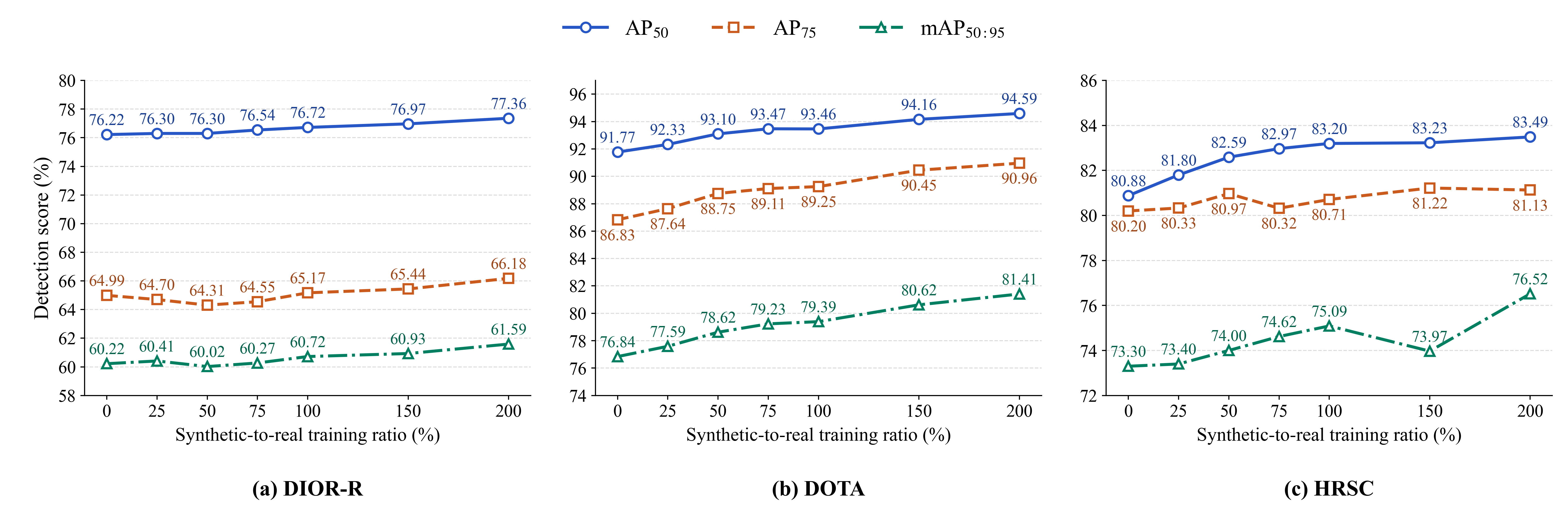}
\caption{Detection scores across seven augmentation ratios. Vertical scales vary by dataset.}\label{f15}
\end{figure}

Among the ratios tested, mAP$_{50{:}95}$ peaks at 200\% on all three datasets (Table~\ref{t11} and Fig.~\ref{f15}). Relative to training on real images alone, the gains are 1.37, 4.57, and 3.22 percentage points on DIOR-R, DOTA, and HRSC, respectively.

\begin{figure}[!htbp]
\centering
\includegraphics[width=\linewidth,height=.73\textheight,keepaspectratio]{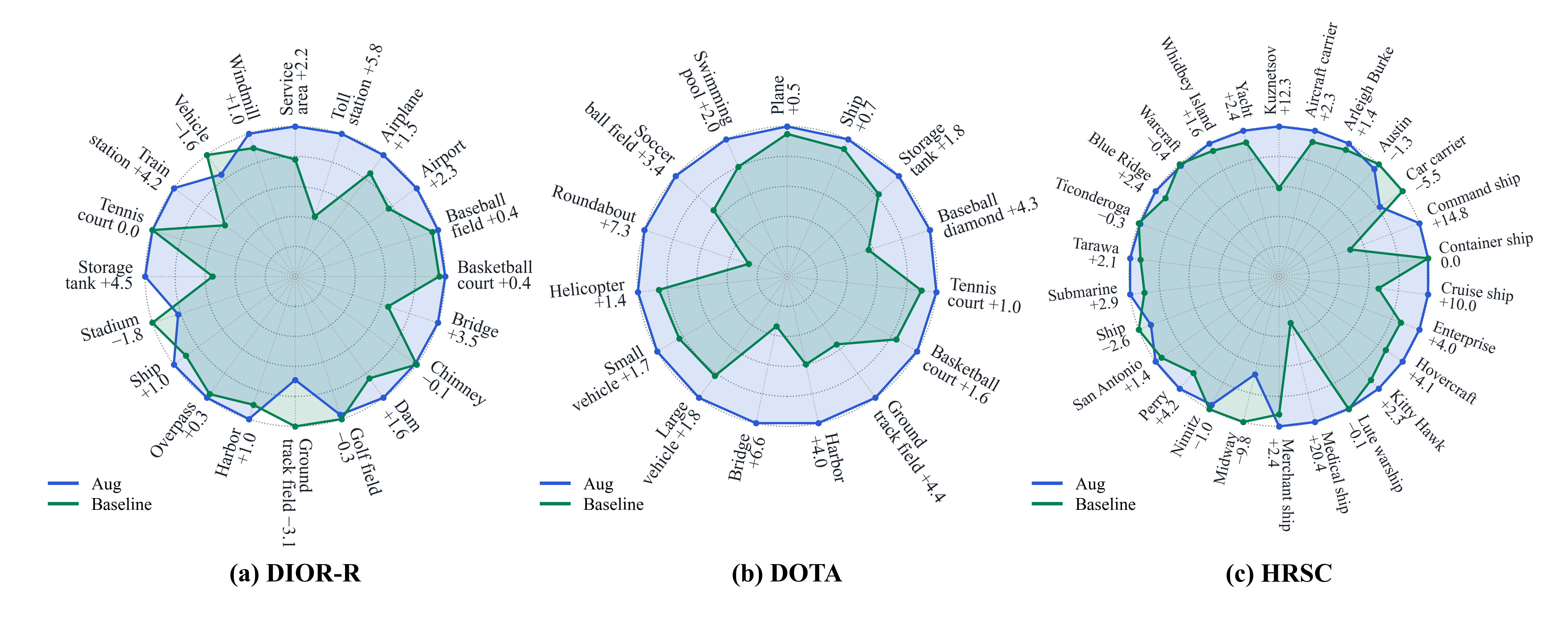}
\caption{Class-wise baseline and augmented scores. Outer labels show differences (Aug $-$ Baseline) in percentage points.}\label{f16}
\end{figure}

In Fig.~\ref{f16}, augmented scores exceed the baseline for 14 classes on DIOR-R, 15 on DOTA, and 17 on HRSC. These results indicate that images generated by ShadowScape can supplement training across classes and are useful for downstream detection.

Table~\ref{t12} compares the two generation methods across detectors on DOTA. At 200\% augmentation, ShadowScape improves mAP$_{50{:}95}$ over AeroGen~\cite{r40} by 1.23 percentage points for YOLOv8-OBB and 1.26 percentage points for R3Det~\cite{r58}.
\begin{table}[!htbp]
\centering\small
\caption{Detection mAP$_{50{:}95}$ (\%) on DOTA at 200\% augmentation. $\Delta$ is the gain over AeroGen in percentage points.}\label{t12}
\setlength{\tabcolsep}{5pt}\renewcommand{\arraystretch}{1.13}
\begin{adjustbox}{max width=\linewidth}
\begin{tabular}{lcccc}
\toprule
Detector & Real only & + AeroGen & + ShadowScape & $\Delta$ (pp) \\
\midrule
YOLOv8-OBB & 76.84 & 80.18 & 81.41 & +1.23 \\
R3Det & 77.03 & 80.63 & 81.89 & +1.26 \\
\bottomrule
\end{tabular}
\end{adjustbox}
\end{table}

\FloatBarrier
\section{Discussion}
Object contours and cast shadows provide complementary spatial information for layout-conditioned remote sensing image generation. The shape codebook constrains occupancy within rotated boxes, while shadow conditions extend the constraints into the surrounding area. The ablations show that geometry accounts for most of the performance gain and that shadow conditioning further improves generation quality.

In the intervention experiments, shifting shadows produces a larger drop in mean detection confidence than removing them, whereas removal has a greater effect on predicted depth within objects. Relative depth rankings within objects remain fairly stable under both interventions. These results indicate that detection and depth estimation respond differently to shadow changes.

\begin{figure}[!htbp]
\centering
\includegraphics[width=\linewidth,height=.73\textheight,keepaspectratio]{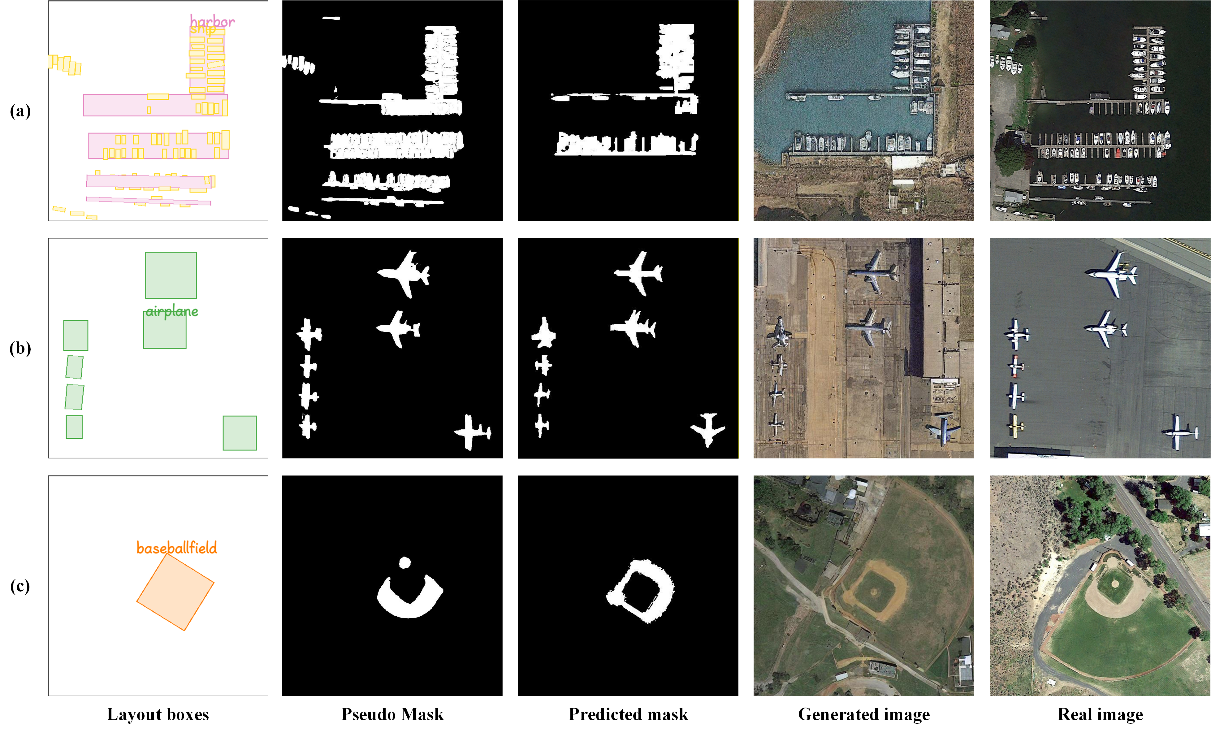}
\caption{Limitations of layout-conditioned generation in (a) a marina, (b) an airport apron, and (c) a baseball field.}\label{f17}
\end{figure}

Figure~\ref{f17} illustrates three types of discrepancies under layout constraints. In Fig.~\ref{f17}(a), the predicted mask omits the two lower rows of piers and nearby boats in the marina. Land replaces the corresponding area in the generated image. In Fig.~\ref{f17}(b), the airplane in the lower right roughly matches the specified location, but its fuselage axis is nearly perpendicular to that in the reference image. The rotated box does not uniquely determine its heading. In Fig.~\ref{f17}(c), the predicted baseball field mask more closely resembles a closed ring than the pseudo-mask does. The generated infield remains recognizable, but the extent of the outfield and the surrounding roads differ from the reference.

These discrepancies warrant different interpretations in light of the input layout. Omitting annotated objects or facilities reduces layout consistency, whereas unspecified backgrounds admit multiple plausible outcomes. Shape prediction errors may also affect shadow generation because predicted occupancy determines the spatial support of the shadow branch. If an object is missing from the occupancy map, the region in which shadows can be generated around it may also shrink.

The current image-level elevation gate cannot fully capture height differences among instances in a scene. Pseudo-supervision based on local brightness may also mistake dark surfaces for shadows. Future work could incorporate instance heights and solar azimuth and elevation angles, and use annotated shadows to assess projection direction and length. This would help distinguish visually plausible brightness variations from cast shadows consistent with actual imaging conditions.

\section{Conclusion}
We proposed ShadowScape, a framework for remote sensing image generation with control over shape and shadow. A shape codebook and weighted decoding predict contours from rotated boxes. Class-level relative elevation priors and teacher--student distillation enable the model to predict soft shadows and illumination attenuation from layouts. Both spatial conditions guide diffusion through a multi-scale adapter. Inference requires only object classes and rotated boxes.

Experiments on DIOR-R, DOTA, and HRSC show that joint shape and shadow modeling improves object structure and local lighting consistency in generated imagery. Shadow interventions further show that both the presence and position of shadows affect visual model predictions. Adding generated samples to detector training also improves overall detection performance on real test sets.
\FloatBarrier


\begin{thebibliography}{60}
\small\setlength{\itemsep}{2pt}\setlength{\itemsep}{2pt}\setlength{\itemsep}{2pt}
\bibitem{r1} K. Li, G. Wan, G. Cheng, L. Meng, J. Han, Object Detection in Optical Remote Sensing Images: A Survey and A New Benchmark, ISPRS Journal of Photogrammetry and Remote Sensing 159 (2020) 296--307. \url{https://doi.org/10.1016/j.isprsjprs.2019.11.023} doi:10.1016/j.isprsjprs.2019.11.023.

\bibitem{r2} X. Zhang, L. Han, L. Han, L. Zhu, How well do deep learning-based methods for land cover classification and object detection perform on high resolution remote sensing imagery? Remote Sensing 12(3) (2020) 417. \url{https://doi.org/10.3390/rs12030417.}

\bibitem{r3} Z. Zheng, Y. Zhong, J. Wang, A. Ma, L. Zhang, Building damage assessment for rapid disaster response with a deep object-based semantic change detection framework: From natural disasters to man-made disasters, Remote Sensing of Environment 265 (2021) 112636. \url{https://doi.org/10.1016/j.rse.2021.112636.}

\bibitem{r4} P. Chlap, H. Min, N. Vandenberg, J. Dowling, L. Holloway, A. Haworth, A review of medical image data augmentation techniques for deep learning applications, Journal of Medical Imaging and Radiation Oncology 65(5) (2021) 545--563. \url{https://doi.org/10.1111/1754-9485.13261.}

\bibitem{r5} M. Kisantal, Z. Wojna, J. Murawski, J. Naruniec, K. Cho, Augmentation for small object detection (2019). \url{https://arxiv.org/abs/1902.07296.}

\bibitem{r6} W. Liu, D. Anguelov, D. Erhan, C. Szegedy, S. Reed, C.-Y. Fu, A. C. Berg, SSD: Single Shot MultiBox Detector, in: Computer Vision -- ECCV 2016, 2016, pp. 21--37. \url{https://doi.org/10.1007/978-3-319-46448-0_2.}

\bibitem{r7} D. Dwibedi, I. Misra, M. Hebert, Cut, paste and learn: Surprisingly easy synthesis for instance detection, in: Proceedings of the IEEE International Conference on Computer Vision, 2017, pp. 1301--1310.

\bibitem{r8} J. Sohl-Dickstein, E. Weiss, N. Maheswaranathan, S. Ganguli, Deep unsupervised learning using nonequilibrium thermodynamics, in: International Conference on Machine Learning, 2015, pp. 2256--2265.

\bibitem{r9} J. Ho, A. Jain, P. Abbeel, Denoising diffusion probabilistic models, Advances in neural information processing systems 33 (2020) 6840--6851.

\bibitem{r10} Y. Song, J. Sohl-Dickstein, D. P. Kingma, A. Kumar, S. Ermon, B. Poole, Score-based generative modeling through stochastic differential equations, arXiv preprint arXiv:2011.13456 (2020).

\bibitem{r11} A. Q. Nichol, P. Dhariwal, Improved denoising diffusion probabilistic models, in: International Conference on Machine Learning, 2021, pp. 8162--8171.

\bibitem{r12} P. Dhariwal, A. Nichol, Diffusion models beat gans on image synthesis, Advances in neural information processing systems 34 (2021) 8780--8794.

\bibitem{r13} R. Rombach, A. Blattmann, D. Lorenz, P. Esser, B. Ommer, High-Resolution Image Synthesis with Latent Diffusion Models, in: Proceedings of the IEEE/CVF Conference on Computer Vision and Pattern Recognition, 2022, pp. 10684--10695.

\bibitem{r14} A. Ramesh, P. Dhariwal, A. Nichol, C. Chu, M. Chen, Hierarchical text-conditional image generation with clip latents (2022). \url{http://arxiv.org/abs/2204.06125} arXiv:2204.06125.

\bibitem{r15} C. Saharia, W. Chan, S. Saxena, L. Li, J. Whang, E. L. Denton, K. Ghasemipour, R. Gontijo Lopes, B. Karagol Ayan, T. Salimans, et al., Photorealistic text-to-image diffusion models with deep language understanding, Advances in neural information processing systems 35 (2022) 36479--36494.

\bibitem{r16} D. Podell, Z. English, K. Lacey, A. Blattmann, T. Dockhorn, J. M\"uller, J. Penna, R. Rombach, Sdxl: Improving latent diffusion models for high-resolution image synthesis, in: International Conference on Learning Representations, Vol. 2024, 2024, pp. 1862--1874.

\bibitem{r17} L. Zhang, A. Rao, M. Agrawala, Adding Conditional Control to Text-to-Image Diffusion Models, in: Proceedings of the IEEE/CVF International Conference on Computer Vision, 2023, pp. 3836--3847.

\bibitem{r18} C. Mou, X. Wang, L. Xie, Y. Wu, J. Zhang, Z. Qi, Y. Shan, T2I-Adapter: Learning Adapters to Dig out More Controllable Ability for Text-to-Image Diffusion Models (2023). \url{http://arxiv.org/abs/2302.08453} arXiv:2302.08453.

\bibitem{r19} Y. Li, H. Liu, Q. Wu, F. Mu, J. Yang, J. Gao, C. Li, Y. J. Lee, GLIGEN: Open-Set Grounded Text-to-Image Generation, in: Proceedings of the IEEE/CVF Conference on Computer Vision and Pattern Recognition, 2023, pp. 22511--22521.

\bibitem{r20} J. Xie, Y. Li, Y. Huang, H. Liu, W. Zhang, Y. Zheng, M. Z. Shou, BoxDiff: Text-to-Image Synthesis with Training-Free Box-Constrained Diffusion, in: Proceedings of the IEEE/CVF International Conference on Computer Vision, 2023, pp. 7452--7461.

\bibitem{r21} Y. Kim, J. Lee, J.-H. Kim, J.-W. Ha, J.-Y. Zhu, Dense Text-to-Image Generation with Attention Modulation, in: Proceedings of the IEEE/CVF International Conference on Computer Vision, 2023, pp. 7701--7711.

\bibitem{r22} H. Xue, Z. Huang, Q. Sun, L. Song, W. Zhang, Freestyle Layout-to-Image Synthesis, in: Proceedings of the IEEE/CVF Conference on Computer Vision and Pattern Recognition, 2023, pp. 14256--14266.

\bibitem{r23} P. Mamassian, D. C. Knill, D. Kersten, The perception of cast shadows, Trends in Cognitive Sciences 2(8) (1998) 288--295. \url{https://doi.org/10.1016/S1364-6613(98)01204-2.}

\bibitem{r24} A. Karnieli, O. Fried, Y. Hel-Or, DeepShadow: Neural Shape from Shadow, in: Computer Vision -- ECCV 2022, 2022. \url{https://doi.org/10.1007/978-3-031-20086-1_24.}

\bibitem{r25} D. Danier, M. Ayg\"un, C. Li, H. Bilen, O. Mac Aodha, DepthCues: Evaluating Monocular Depth Perception in Large Vision Models, in: Proceedings of the IEEE/CVF Conference on Computer Vision and Pattern Recognition, 2025.

\bibitem{r26} Y. Zhong, X. Liu, D. Zhai, J. Jiang, X. Ji, Shadows Can Be Dangerous: Stealthy and Effective Physical-World Adversarial Attack by Natural Phenomenon, in: Proceedings of the IEEE/CVF Conference on Computer Vision and Pattern Recognition, 2022, pp. 15324--15333.

\bibitem{r27} T. van Dijk, G. de Croon, How Do Neural Networks See Depth in Single Images?, in: Proceedings of the IEEE/CVF International Conference on Computer Vision, 2019, pp. 2183--2191.

\bibitem{r28} P. M. Dare, Shadow Analysis in High-Resolution Satellite Imagery of Urban Areas, Photogrammetric Engineering \& Remote Sensing 71(2) (2005) 169--177.

\bibitem{r29} P. Isola, J.-Y. Zhu, T. Zhou, A. A. Efros, Image-to-image translation with conditional adversarial networks, in: Proceedings of the IEEE Conference on Computer Vision and Pattern Recognition, 2017, pp. 1125--1134.

\bibitem{r30} T. Park, M.-Y. Liu, T.-C. Wang, J.-Y. Zhu, Semantic image synthesis with spatially-adaptive normalization, in: Proceedings of the IEEE/CVF Conference on Computer Vision and Pattern Recognition, 2019, pp. 2337--2346.

\bibitem{r31} W. Sun, T. Wu, Image Synthesis from Reconfigurable Layout and Style, in: Proceedings of the IEEE/CVF International Conference on Computer Vision, 2019, pp. 10531--10540.

\bibitem{r32} G. Zheng, X. Zhou, X. Li, Z. Qi, Y. Shan, X. Li, Layoutdiffusion: Controllable diffusion model for layout-to-image generation, in: 2023 IEEE/CVF Conference on Computer Vision and Pattern Recognition (CVPR), IEEE, 2023, pp. 22490--22499.

\bibitem{r33} X. Wang, T. Darrell, S. S. Rambhatla, R. Girdhar, I. Misra, Instancediffusion: Instance-level control for image generation, in: 2024 IEEE/CVF Conference on Computer Vision and Pattern Recognition (CVPR), IEEE, 2024, pp. 6232--6242.

\bibitem{r34} A. Van Den Oord, O. Vinyals, et al., Neural discrete representation learning, Advances in neural information processing systems 30 (2017).

\bibitem{r35} P. Esser, R. Rombach, B. Ommer, Taming Transformers for High-Resolution Image Synthesis, in: Proceedings of the IEEE/CVF Conference on Computer Vision and Pattern Recognition, 2021, pp. 12873--12883.

\bibitem{r36} S. Khanna, P. Liu, L. Zhou, C. Meng, R. Rombach, M. Burke, D. Lobell, S. Ermon, DiffusionSat: A Generative Foundation Model for Satellite Imagery (2023). \url{http://arxiv.org/abs/2312.03606} arXiv:2312.03606.

\bibitem{r37} A. Toker, M. Eisenberger, D. Cremers, L. Leal-Taixe, SatSynth: Augmenting Image-Mask Pairs through Diffusion Models for Aerial Semantic Segmentation (2024). \url{http://arxiv.org/abs/2403.16605} arXiv:2403.16605.

\bibitem{r38} D. Tang, X. Cao, X. Hou, D. Meng, CRS-Diff: Controllable Remote Sensing Image Generation With Diffusion Model, IEEE Transactions on Geoscience and Remote Sensing 62 (2024) 1--14.

\bibitem{r39} Z. Ye, Z. Xin, Z. Zou, D. Li, Z. Gong, H. Chen, D. Wang, X. Hu, D. Yin, Z. Zhong, Y. Zhou, X. Cao, X. Yang, Y. Li, H. Li, F. Xu, H. Wang, J. Yan, ControlEarth: Controllable ultra-high-resolution image generation for Earth observation, arXiv preprint arXiv:2612.06315 (2026).

\bibitem{r40} D. Tang, X. Cao, X. Wu, J. Li, J. Yao, X. Bai, D. Jiang, Y. Li, D. Meng, AeroGen: Enhancing Remote Sensing Object Detection with Diffusion-Driven Data Generation (2024). \url{http://arxiv.org/abs/2411.15497} arXiv:2411.15497.

\bibitem{r41} M. Zhang, Y. Liu, Y. Liu, Y. Zhao, Q. Ye, CC-Diff: Enhancing Contextual Coherence in Remote Sensing Image Synthesis (2024). \url{http://arxiv.org/abs/2412.08464} arXiv:2412.08464.

\bibitem{r42} W. Wang, Y. Zhao, M. Ma, M. Liu, Z. Jiang, Y. Chen, J. Li, Ficgen: Frequency-inspired contextual disentanglement for layout-driven degraded image generation, in: Proceedings of the IEEE/CVF International Conference on Computer Vision, 2025, pp. 19097--19107.

\bibitem{r43} Z. Ye, S. Ma, J. Yang, X. Yang, Y. Yang, Z. Gong, X. Yang, H. Wang, Object Fidelity Diffusion for Remote Sensing Image Generation (2026). \url{http://arxiv.org/abs/2508.10801} arXiv:2508.10801.

\bibitem{r44} S. Luo, H. Shen, H. Li, Y. Chen, Shadow removal based on separated illumination correction for urban aerial remote sensing images, Signal Processing 165 (2019) 197--208.

\bibitem{r45} C. Shao, H. Li, H. Shen, Generative shadow synthesis and removal for remote sensing images through embedding illumination models, IEEE Transactions on Geoscience and Remote Sensing 63 (2025) 1--15.

\bibitem{r46} R. Mar\'i, G. Facciolo, T. Ehret, Multi-date Earth observation NeRF: The detail is in the shadows, in: Proceedings of the IEEE/CVF Conference on Computer Vision and Pattern Recognition Workshops, 2023, pp. 2035--2045. DOI.

\bibitem{r47} N. Behari, A. Dave, K. Tiwary, W. Yang, R. Raskar, SUNDIAL: 3D satellite understanding through direct, ambient, and complex lighting decomposition, in: Proceedings of the IEEE/CVF Conference on Computer Vision and Pattern Recognition Workshops, 2024, pp. 522--532. DOI.

\bibitem{r48} Q. Liu, J. You, J. Wang, X. Tao, B. Zhang, L. Niu, Shadow generation for composite image using diffusion model, in: Proceedings of the IEEE/CVF Conference on Computer Vision and Pattern Recognition, 2024, pp. 8121--8130. DOI.

\bibitem{r49} H. Zhao, Q. Liu, X. Tao, L. Niu, G. Zhai, Shadow generation using diffusion model with geometry prior, in: Proceedings of the IEEE/CVF Conference on Computer Vision and Pattern Recognition, 2025, pp. 7603--7612. DOI.

\bibitem{r50} L. Yao, F. Liu, D. Chen, C. Zhang, Y. Wang, Z. Chen, W. Xu, S. Di, Y. Zheng, RemoteSAM: Towards segment anything for Earth observation, arXiv preprint arXiv:2505.18022 (2025).

\bibitem{r51} A. Radford, J. W. Kim, C. Hallacy, A. Ramesh, G. Goh, S. Agarwal, G. Sastry, A. Askell, P. Mishkin, J. Clark, et al., Learning transferable visual models from natural language supervision, in: International Conference on Machine Learning, 2021, pp. 8748--8763.

\bibitem{r52} G.-S. Xia, X. Bai, J. Ding, Z. Zhu, S. Belongie, J. Luo, M. Datcu, M. Pelillo, L. Zhang, DOTA: A large-scale dataset for object detection in aerial images, in: Proceedings of the IEEE Conference on Computer Vision and Pattern Recognition, 2018, pp. 3974--3983.

\bibitem{r53} Z. Liu, L. Yuan, L. Weng, Y. Yang, A high resolution optical satellite image dataset for ship recognition and some new baselines, in: International Conference on Pattern Recognition Applications and Methods, 2017, pp. 324--331.

\bibitem{r54} M. Heusel, H. Ramsauer, T. Unterthiner, B. Nessler, S. Hochreiter, GANs trained by a two time-scale update rule converge to a local Nash equilibrium, Advances in Neural Information Processing Systems 30 (2017) 6629--6640.

\bibitem{r55} M. Bi\'nkowski, D. J. Sutherland, M. Arbel, A. Gretton, Demystifying MMD GANs, arXiv preprint arXiv:1801.01401 (2018). arXiv.

\bibitem{r56} S. Jayasumana, S. Ramalingam, A. Veit, D. Glasner, A. Chakrabarti, S. Kumar, Rethinking FID: Towards a better evaluation metric for image generation, in: Proceedings of the IEEE/CVF Conference on Computer Vision and Pattern Recognition, 2024, pp. 9307--9315.

\bibitem{r57} G. Jocher, A. Chaurasia, J. Qiu, Ultralytics YOLOv8 (2023). GitHub.

\bibitem{r58} X. Yang, J. Yan, Z. Feng, T. He, R3Det: Refined single-stage detector with feature refinement for rotating object, in: Proceedings of the AAAI Conference on Artificial Intelligence 35 (2021) 3163--3171. DOI.

\bibitem{r59} P.-T. Jiang, C.-B. Zhang, Q. Hou, M.-M. Cheng, Y. Wei, LayerCAM: Exploring hierarchical class activation maps for localization, IEEE Transactions on Image Processing 30 (2021) 5875--5888. DOI.

\bibitem{r60} L. Yang, B. Kang, Z. Huang, X. Xu, J. Feng, H. Zhao, Depth Anything: Unleashing the power of large-scale unlabeled data, in: Proceedings of the IEEE/CVF Conference on Computer Vision and Pattern Recognition, 2024, pp. 10371--10381.

\end{thebibliography}
\end{document}